\documentclass[letterpaper,journal]{IEEEtran}
\usepackage{amsmath,amsfonts}
\DeclareMathOperator*{\argmin}{arg\,min}
\usepackage{algorithmic}
\usepackage{algorithm}
\usepackage{array}
\usepackage{booktabs}
\usepackage[caption=false,font=normalsize,labelfont=sf,textfont=sf]{subfig}
\usepackage{textcomp}
\usepackage{stfloats}
\usepackage{afterpage}
\usepackage{placeins}
\usepackage{url}
\usepackage{verbatim}
\usepackage{graphicx}

\usepackage{cite}
\begin{document}

\title{UC-SLAM: A Multimodal SLAM Framework Integrating 4-D Millimeter-Wave Radar and LiDAR for Adverse Weather and Complex Road Conditions}

\author{Weisheng Gong, Chen He, \IEEEmembership{Member, IEEE}, and Z. Jane Wang, \IEEEmembership{Fellow, IEEE}%
\thanks{Weisheng Gong and Chen He are with Northwest University, Xi'an 710069, China. Z. Jane Wang is with the University of British Columbia, Vancouver, BC V6T 1Z4, Canada. Corresponding author: Chen He (e-mail: chenhe@nwu.edu.cn). This work was supported in part by the National Natural Science Foundation of China under Grant 62671495, the Shaanxi Natural Science Foundation under Grant 2025JC-JCQN-088, and the Xi'an Science and Technology Project under Grant 25ZQRC00001.}}


\maketitle

\begin{abstract}
Compound adverse weather, low illumination, and road impacts jointly degrade geometric, visual, and inertial measurements. This paper presents UC-SLAM, an environment-adaptive multisensor SLAM system built around three coordinated radar--LiDAR reliability mechanisms. The unified snow-rejection policy (USP) gives range-consistent static radar support first-priority veto authority over Doppler-motion and free-space/isolation rejection, then applies frame-level guards to regulate the resulting point set. Residual-Only Radar Plane Refinement (RAPR) blends radar-supported and LiDAR plane normals for pose-residual evaluation while retaining LiDAR-derived plane parameters in the persistent map. Weather-Adaptive Radar Weighting (WARW) scales radar residuals by a self-quality factor derived from the static-return ratio, reducing radar influence to its numerical floor when static support is insufficient. A vision-language model (VLM) selects scene-dependent sensor settings from RGB imagery.
We evaluate localization and mapping on 14 selected DIDLM sequences and six regular-scene NTU4DRadLM sequences. Across DIDLM, UC-SLAM achieves a mean translational ATE RMSE of 7.86~m, compared with 9.32~m for Fast-LiVO2, while producing clearer rainy-scene maps.
\end{abstract}


\section{Introduction}

Mobile robots and autonomous vehicles rely on accurate state estimation for safe and reliable operation \cite{b1,b3,b5,b6,b12}. Adverse road environments affect sensing and motion estimation in distinct ways: precipitation degrades LiDAR returns, road impacts perturb inertial measurements, and low illumination weakens RGB tracking. Their coexistence calls for scene-aware assessment of measurement reliability within the estimator.

\begin{figure}[!t]
    \centering
    \includegraphics[width=2.85cm,height=2cm]{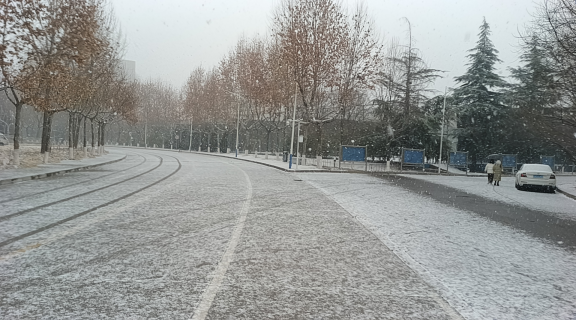}\includegraphics[width=2.85cm,height=2cm]{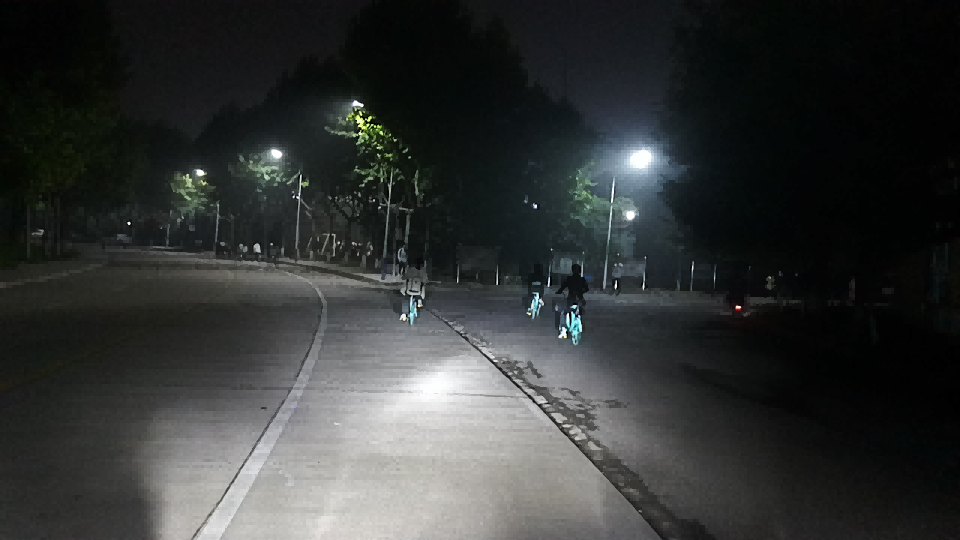}\includegraphics[width=2.85cm,height=2cm]{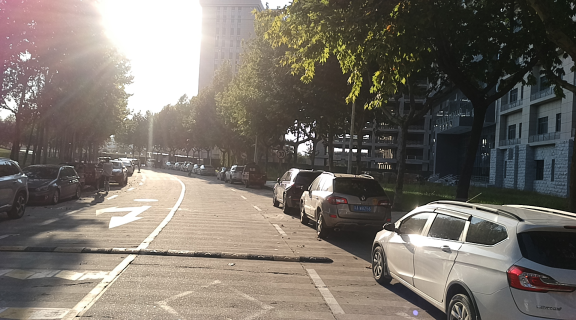} \\
    \makebox[2.85cm][c]{(a)}\makebox[2.85cm][c]{(b)}\makebox[2.85cm][c]{(c)}\\
    \includegraphics[width=2.85cm,height=2cm]{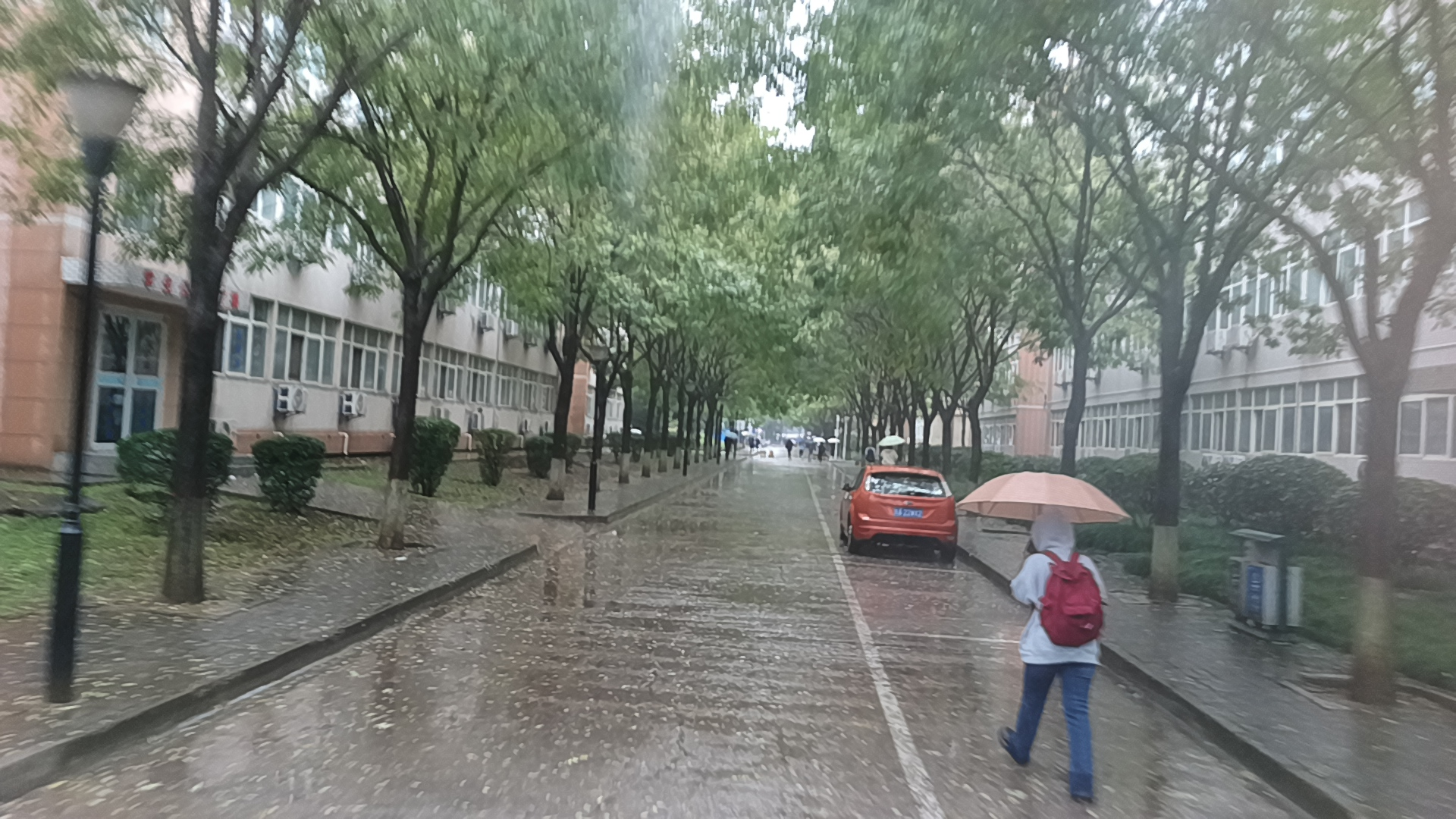}\includegraphics[width=2.85cm,height=2cm]{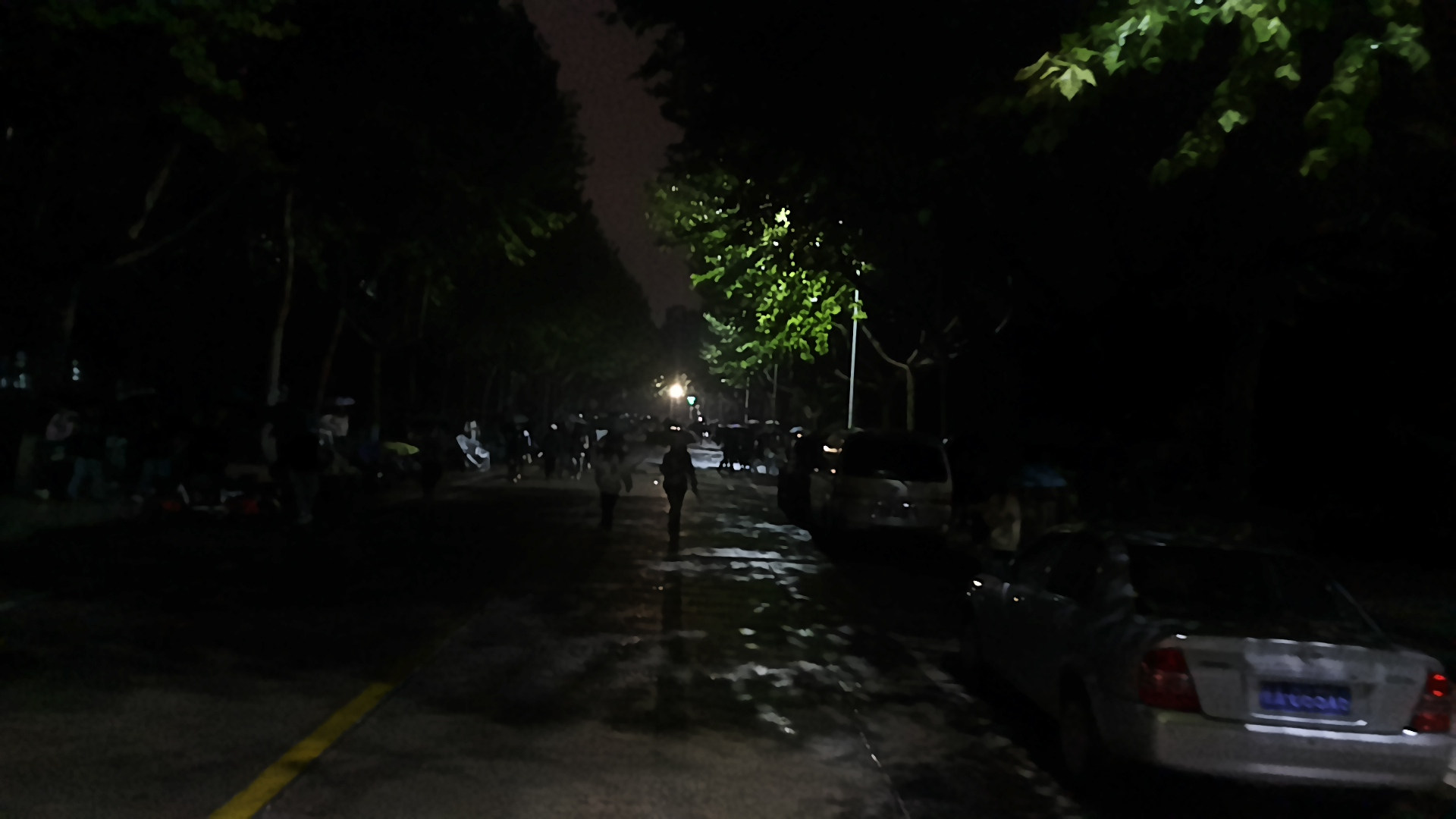}\includegraphics[width=2.85cm,height=2cm]{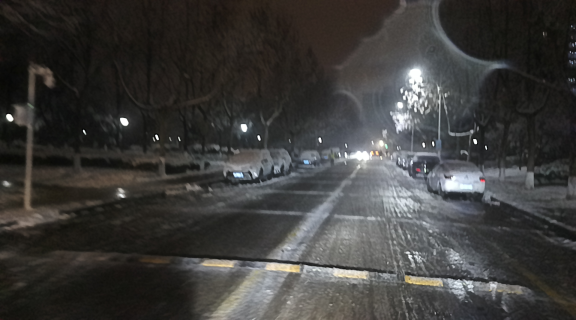} \\
    \makebox[2.85cm][c]{(d)}\makebox[2.85cm][c]{(e)}\makebox[2.85cm][c]{(f)}
    \caption{(a) Heavy snowfall conditions.
(b) Low-light illumination.
(c) Road with multiple speed bumps.
(d) Potholed terrain.
(e) Dark night with weak lighting and crowded pedestrians.
(f) A snowy night with speed bumps.}
    \label{fig:adverse-conditions}
\end{figure}

Each sensing modality provides distinct information under different operating conditions. Cameras provide appearance cues, LiDAR supplies geometric structure, and IMUs support high-rate motion estimation. 4-D mmWave radar provides Doppler-based ego-motion information and operates in precipitation; confidence weighting accounts for sparse returns and dynamic clutter during fusion. The conditions motivating this work are illustrated in Fig.~\ref{fig:adverse-conditions}.

Precipitation may add isolated LiDAR returns, road impacts perturb inertial propagation, and low illumination weakens visual tracking. Doppler radar provides an independent velocity cue, with static confidence and residual-based weighting addressing sparse returns and dynamic clutter. UC-SLAM assesses complementary observations jointly and adapts their treatment to the scene.

Multisensor state estimation combines complementary measurements through sensor selection, reliability assessment, and observation weighting. Recent work addresses LiDAR denoising and loop closure \cite{b36}, dynamic-scene RGB-D SLAM \cite{b37}, tightly coupled GNSS/inertial/vision/LiDAR estimation \cite{b38}, continuous-time LiDAR-inertial-camera smoothing \cite{b39}, and camera exposure control for visual SLAM \cite{b40}. Building on these directions, this work coordinates sensing and estimation for co-occurring weather, illumination, road-vibration, and traffic effects, with scene-dependent processing across radar, LiDAR, vision, and inertial measurements.

UC-SLAM (Unfavorable-Condition SLAM) treats adverse-condition operation as a system-integration problem, coordinating 4-D mmWave radar, LiDAR, RGB/IR imaging, and IMU measurements in one state-estimation pipeline. The VLM maps weather, road, illumination, and traffic labels to radar weighting and LiDAR rejection, IMU process covariance, RGB/IR selection, and Doppler rejection, respectively. Scene updates run every 5~s, while sensor-level estimation continues at its normal update rate.

The main contributions of this work are as follows:
\begin{enumerate}
\item We formulate USP as a priority-ordered radar--LiDAR rejection policy in which range-consistent static radar support has explicit veto priority over Doppler-motion and free-space/isolation rejection. A frame-level support check and rejection-rate rollback extend this pointwise decision to a guarded scan-level output.
\item We develop RAPR to blend a support-weighted radar plane normal into pose-residual evaluation while preserving a LiDAR-only persistent map state, separating radar's local residual role from map construction.
\item We introduce the WARW radar self-quality factor, computed from the static-return ratio and multiplied into the radar residual weight, linking frame-level radar reliability to its estimator influence; weather and geometric-degeneracy weights remain separate factors.
\item We evaluate the complete system on 14 selected DIDLM sequences and six regular-scene NTU4DRadLM sequences, with trajectory, mapping, and runtime comparisons.
\end{enumerate}

\section{Related Work}

\begin{figure*}[!t]
    \centering
    \includegraphics[width=\textwidth]{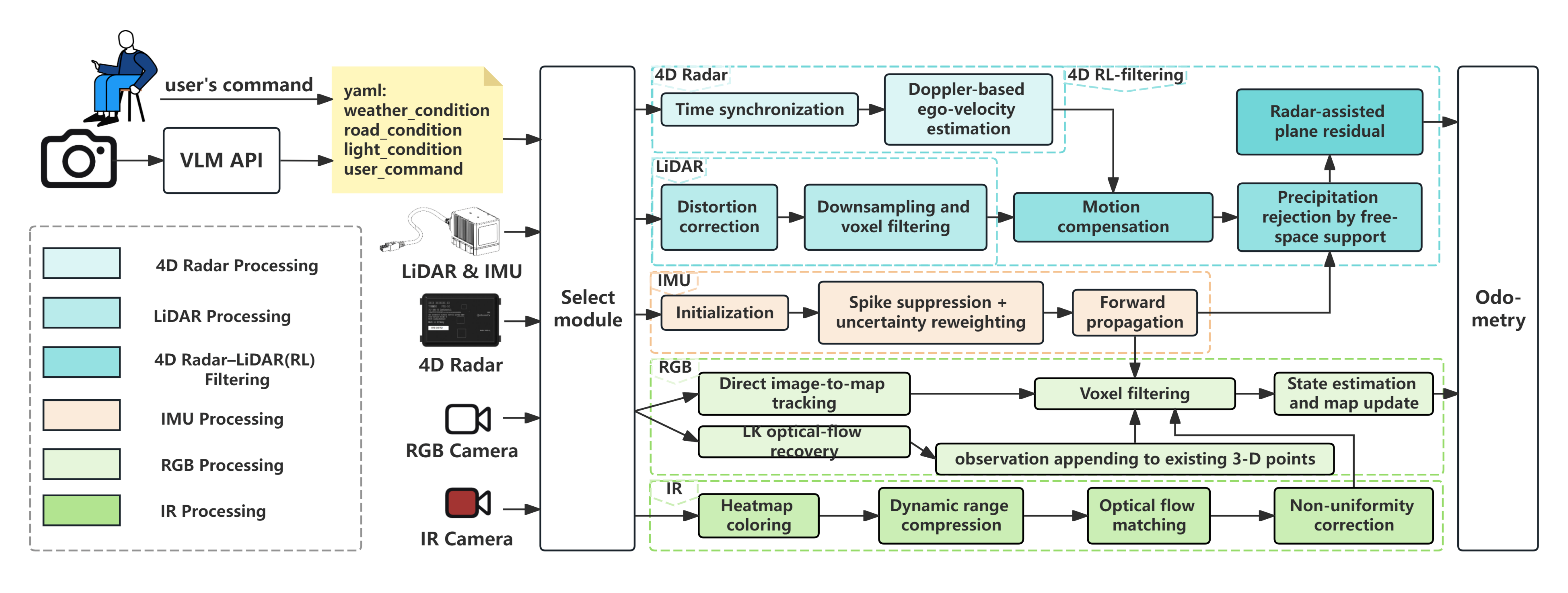}
    \caption{System overview of UC-SLAM.}
    \label{fig:system-overview}
\end{figure*}

Real-world autonomous driving and mobile robot navigation combine low illumination, adverse weather, uneven roads, and dynamic traffic. Multisensor SLAM draws on complementary visual, geometric, and inertial observations, with estimator design shaped by measurement models, synchronization, computational load, and the uncertainty assigned to each sensor. Existing work can be viewed through several connected lines: visual and visual--inertial estimation, LiDAR and LiDAR--inertial odometry, tightly coupled LiDAR--visual--inertial systems, and scene-aware sensing or mapping.

\textbf{Visual and visual--inertial estimation:} Feature-based systems such as ORB-SLAM and ORB-SLAM2 use persistent visual features for camera pose estimation and map construction \cite{b13,b14}. Direct methods, including LSD-SLAM, DSO, and SVO, formulate image alignment using photometric or semi-direct constraints \cite{b6,b15,b16,b17,b18}. VINS-Mono combines visual feature observations with pre-integrated IMU measurements in a tightly coupled nonlinear optimization framework; loop detection supports relocalization and pose-graph correction \cite{b22}. Together, these methods establish complementary ways to use image appearance and inertial motion for metric state estimation.

\textbf{LiDAR and LiDAR--inertial estimation:} LOAM and its variants, including LeGO-LOAM and LOAM-Livox, develop scan-registration and mapping pipelines for spinning and solid-state LiDARs \cite{b19,b20,b21}. LIO-SAM represents LiDAR--inertial odometry in a factor graph, using IMU pre-integration for scan deskewing and motion initialization while allowing loop-closure and absolute-position factors to contribute to optimization \cite{b29}. FAST-LIO2 instead registers raw LiDAR points directly to a local map within an iterated Kalman filter and maintains that map with an incremental k-d tree \cite{b23}. Direct LiDAR--inertial odometry also incorporates continuous-time motion correction \cite{b24}. These systems illustrate different tradeoffs between scan features, direct point registration, and optimization-based fusion.

\textbf{LiDAR--visual fusion:} R3LIVE combines LiDAR--inertial geometry with visual--inertial estimation, adding photometric information and color to map points \cite{b30}. FAST-LIVO uses a sparse-direct LiDAR--inertial--visual formulation \cite{b25}. FAST-LIVO2 applies direct LiDAR and image updates in an iterated Kalman filter, associating image patches with map points and using LiDAR plane priors for visual alignment \cite{b31}. These systems provide a basis for examining how scene-dependent sensor quality affects tightly coupled estimates.

\textbf{Scene-aware mechatronic SLAM:} Robust mechatronic SLAM draws on complementary strategies such as point-cloud denoising, dynamic-scene interpretation, multisensor fusion, asynchronous measurement handling, and adaptive imaging. UC-SLAM adopts a scene-adaptive system-level design that links scene labels to radar/LiDAR processing, IMU uncertainty, and RGB/IR selection within a shared estimator.

\section{Mechatronic System Architecture}

At the system level, synchronized sensor streams pass through condition-aware preprocessing into a shared odometry and map-update pipeline. A supervisory VLM path updates discrete operating modes asynchronously every 5~s, while the high-rate estimator processes sensor measurements continuously using the active configuration.

UC-SLAM combines Doppler-aided radar--LiDAR processing, visual observation recovery, and IMU spike suppression. LiDAR supplies map geometry; radar provides ego-motion constraints and supports precipitation rejection. Every 5~s, the Doubao-1.5-vision-pro API classifies weather, illumination, road, and traffic conditions from an RGB image. The resulting labels select RGB or IR input and update radar, LiDAR, IMU, and Doppler-rejection settings.

The radar--LiDAR path assigns three distinct roles to radar evidence: USP decides whether an individual LiDAR return is retained, RAPR determines the normal used to evaluate radar point-to-plane residuals, and WARW controls the strength of those residuals in the estimator. These operations act at separate stages---measurement selection, residual geometry, and residual weighting---and share Doppler-derived static-confidence information.

Figure~\ref{fig:radar-lidar-fusion} shows the data flow. Each matched radar frame yields an IRLS velocity estimate used for the EKF observation and radar-point motion compensation. Static confidence and radar-supported ranges guide ordered LiDAR rejection, with safeguards against over-filtering. Visual recovery appends observations to existing map points, and IMU spike gating adjusts inertial measurements.

\subsection{Doppler-Aided Radar--LiDAR Processing}

\begin{figure*}[!t]
    \centering
    \includegraphics[width=\textwidth]{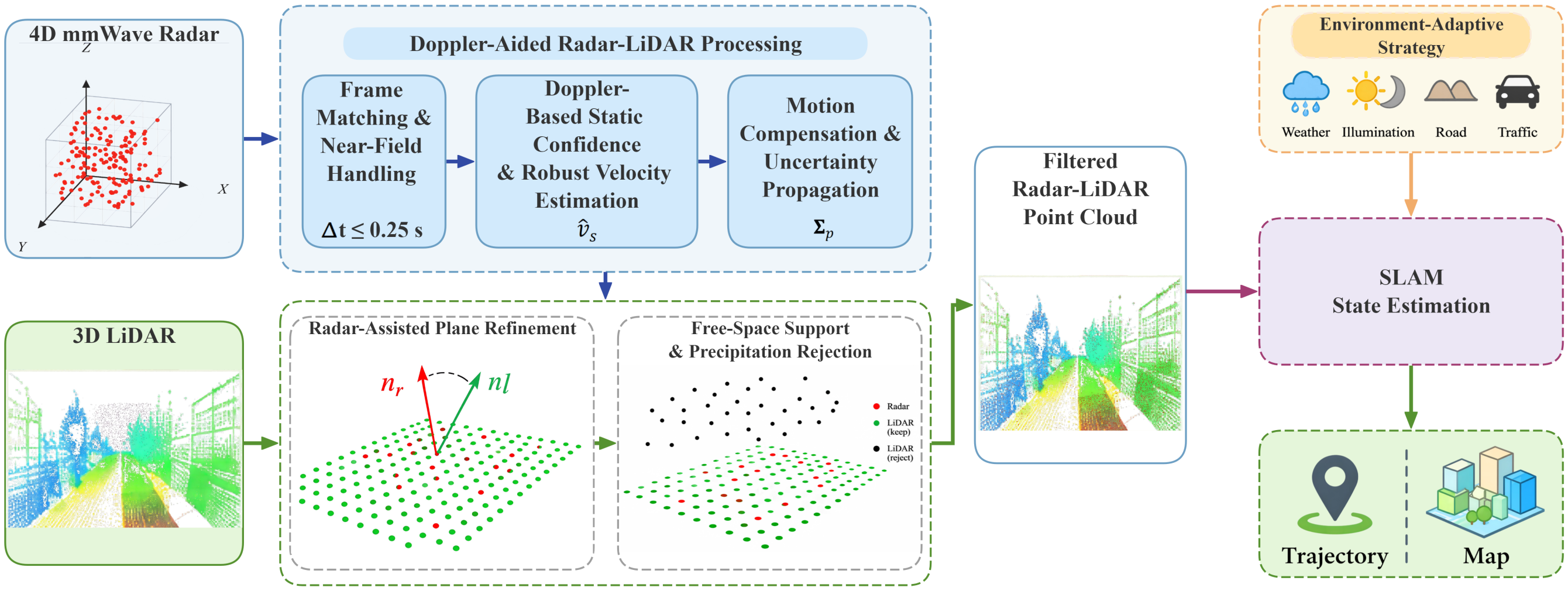}
    \caption{Doppler-aided 4-D mmWave radar--LiDAR processing and its integration with environment-adaptive SLAM.}
    \label{fig:radar-lidar-fusion}
\end{figure*}

The main stages of the Doppler-aided radar--LiDAR pipeline and its integration with environment-adaptive processing and SLAM are illustrated in Fig.~\ref{fig:radar-lidar-fusion}.

\textbf{Frame selection:} For each LiDAR timestamp $t_L$, the radar frame with the closest timestamp is selected:
\begin{equation}
j^* = \argmin_j |t_L-t_{R,j}|, \qquad \Delta t=t_L-t_{R,j^*}.
\label{eq:ucslam-frame-match}
\end{equation}
Here, $j$ indexes radar frames, $j^*$ is the index of the frame selected for LiDAR frame time $t_L$, $t_{R,j}$ is the timestamp of radar frame $j$, and $\Delta t$ is the signed time offset between the selected radar frame and the LiDAR frame. If $|\Delta t|>0.25$~s, the motion-compensation offset is set to zero.

\textbf{Doppler-based static confidence:} Let $\mathbf{n}_i$ be the unit line-of-sight vector of radar return $i$, expressed in the same frame as the carrier velocity $\mathbf{v}_s$, and let $v_{r,i}$ be its measured radial Doppler velocity. Under the adopted sign convention, a static return has predicted radial velocity $-\mathbf{n}_i^{\mathsf T}\mathbf{v}_s$. The residual and soft static confidence are
\begin{align}
v_{\mathrm{res},i} &= v_{r,i}+\mathbf{n}_i^{\mathsf T}\mathbf{v}_s, \\
w_i &= \exp\!\left[-\frac{1}{2}\left(\frac{\max(0,|v_{\mathrm{res},i}|-g_v)}{\sigma_v}\right)^2\right],
\label{eq:ucslam-static-confidence}
\end{align}
Here, $i$ indexes radar returns, $v_{\mathrm{res},i}$ is the radial-velocity residual for return $i$, and $w_i\in[0,1]$ is its soft static-confidence weight. The gate $g_v=0.6$~m/s defines the residual dead zone, and $\sigma_v=0.25$~m/s controls how quickly the weight decays outside that zone. The continuous weight reduces the influence of moving objects and Doppler outliers.

\textbf{Robust radar ego-velocity update:} For static-support candidates, the Doppler model gives $\mathbf{n}_i^{\mathsf T}\mathbf{v}_s\simeq-v_{r,i}$. We estimate carrier velocity by iteratively reweighted least squares (IRLS), combining static confidence $w_i$ with a Huber weight $\omega_i$ to retain directional support in sparse radar data and reduce the influence of large residuals:
\begin{equation}
\hat{\mathbf{v}}_s = \left(\sum_i w_i\omega_i\mathbf{n}_i\mathbf{n}_i^{\mathsf T}\right)^{-1}
\left(\sum_i w_i\omega_i\mathbf{n}_i(-v_{r,i})\right),
\label{eq:ucslam-radar-velocity}
\end{equation}
Here, the sums run over static-support candidate returns; $\hat{\mathbf{v}}_s$ is the estimated carrier velocity; $e_i=\mathbf{n}_i^{\mathsf T}\hat{\mathbf{v}}_s+v_{r,i}$ is the Doppler residual evaluated at the current IRLS iterate; and $\omega_i$ is its Huber weight. The threshold is $\delta_H=0.5$~m/s, and five IRLS iterations are used. The resulting Doppler-derived velocity is used as an absolute velocity observation in the estimator. In the Kalman update, $\mathbf{H}_v$ maps the state to its velocity component, $\mathbf{P}$ is the prior state covariance, $\mathbf{R}_v=\sigma_{\hat v}^2\mathbf{I}$ is the velocity-measurement covariance, $\sigma_{\hat v}=0.20$~m/s is its assumed standard deviation, and $\mathbf{I}$ is the identity matrix. The Kalman gain is $\mathbf{K}_v$, $\mathbf{x}$ is the nominal state, and $\mathbf{v}$ is its velocity component. The operator $\oplus$ applies the state correction using the estimator's state retraction.
\begin{align}
\mathbf{K}_v &= \mathbf{P}\mathbf{H}_v^{\mathsf T}
  (\mathbf{H}_v\mathbf{P}\mathbf{H}_v^{\mathsf T}+\mathbf{R}_v)^{-1}, \\
\mathbf{x} &\leftarrow \mathbf{x}\oplus\mathbf{K}_v(\hat{\mathbf{v}}_s-\mathbf{v}), \\
\mathbf{P} &\leftarrow (\mathbf{I}-\mathbf{K}_v\mathbf{H}_v)\mathbf{P},
\label{eq:ucslam-radar-kalman}
\end{align}
The same estimate $\hat{\mathbf{v}}_s$ is used in the motion-compensation equation below.

\textbf{Motion compensation and measurement uncertainty:} Radar points are transformed from the radar frame $r$ to the body/LiDAR frame $b$ and then to the world frame $w$. The residual displacement due to the inter-frame time offset is compensated using the estimated carrier velocity:
\begin{equation}
\mathbf{p}_w=\mathbf{R}_b^w(\mathbf{R}_r^b\mathbf{p}_r+\mathbf{t}_r^b)+\mathbf{t}_b^w-\hat{\mathbf{v}}_s\Delta t.
\label{eq:ucslam-point-motion}
\end{equation}
Here, $\mathbf{p}_r$ and $\mathbf{p}_w$ are the radar point coordinates in frames $r$ and $w$, respectively; $\mathbf{R}_r^b$ and $\mathbf{R}_b^w$ are the rotations from $r$ to $b$ and from $b$ to $w$; and $\mathbf{t}_r^b$ and $\mathbf{t}_b^w$ are the corresponding translations. The velocity $\hat{\mathbf{v}}_s$ and time offset $\Delta t$ are defined above. For a radar measurement $\mathbf{z}=[r,\alpha,\epsilon]^{\mathsf T}$, where $r$ is range, $\alpha$ is azimuth, and $\epsilon$ is elevation, its Cartesian covariance is propagated as
\begin{equation}
\mathbf{C}_{p}=\mathbf{J}_{p}\operatorname{diag}(\sigma_r^2,\sigma_\alpha^2,\sigma_\epsilon^2)\mathbf{J}_{p}^{\mathsf T}+\varepsilon\mathbf{I},\quad
\mathbf{J}_{p}=\frac{\partial\mathbf{p}_r}{\partial\mathbf{z}},
\label{eq:ucslam-radar-covariance}
\end{equation}
Here, $\mathbf{C}_p$ is the Cartesian covariance of $\mathbf{p}_r$, $\mathbf{J}_p$ is the Jacobian of the spherical-to-Cartesian point mapping with respect to $\mathbf{z}$, and $\operatorname{diag}(\cdot)$ forms a diagonal matrix from the measurement variances. The standard deviations are $\sigma_r=0.15$~m, $\sigma_\alpha=1.0^\circ$, and $\sigma_\epsilon=2.0^\circ$; $\varepsilon=10^{-4}$ is a small regularization constant, and $\mathbf{I}$ is the identity matrix.

\textbf{Residual-Only Radar Plane Refinement (RAPR):} LiDAR provides the persistent map geometry, while radar support refines the local plane normal used in pose-residual evaluation. For the radar points $\{\mathbf{p}_{r,j}\}_{j=1}^{N_r}$ associated with a local LiDAR plane and expressed in its local frame, PCA gives the radar-supported normal:
\begin{equation}
\begin{aligned}
\bar{\mathbf{p}}_r&=\frac{1}{N_r}\sum_{j=1}^{N_r}\mathbf{p}_{r,j},\qquad
\tilde{\mathbf{p}}_{r,j}=\mathbf{p}_{r,j}-\bar{\mathbf{p}}_r,\\
\mathbf{S}_r&=\frac{1}{N_r}\sum_{j=1}^{N_r}\tilde{\mathbf{p}}_{r,j}\tilde{\mathbf{p}}_{r,j}^{\mathsf T},\qquad
\mathbf{S}_r\mathbf{n}_r=\lambda_{\min}\mathbf{n}_r.
\end{aligned}
\label{eq:ucslam-radar-plane-pca}
\end{equation}
Here, $N_r$ is the number of associated radar points, $\bar{\mathbf{p}}_r$ is their centroid, $\mathbf{S}_r$ is their scatter matrix, and $\lambda_{\min}$ is its smallest eigenvalue; the corresponding unit eigenvector $\mathbf{n}_r$ is the radar-supported plane normal. The LiDAR and radar normals are then support-weighted to form the normal used by the pose residual:
\begin{equation}
\begin{aligned}
\mathbf{u} &= (1-\gamma)\mathbf{n}_l+\gamma\,\operatorname{sign}(\mathbf{n}_l^{\mathsf T}\mathbf{n}_r)\mathbf{n}_r,\\
\mathbf{n}' &= \mathbf{u}/\|\mathbf{u}\|,\qquad
\gamma=\min(0.9,\gamma_0s),\quad \gamma_0=0.35.
\end{aligned}
\label{eq:ucslam-plane-normal}
\end{equation}
Here, $\mathbf{n}_l$ and $\mathbf{n}_r$ are unit normals of the LiDAR and radar-supported local planes, respectively; $\mathbf{u}$ is their sign-aligned weighted sum; and $\mathbf{n}'$ is the resulting unit normal. The support ratio $s\in[0,1]$ measures radar support for the local plane, $\gamma_0=0.35$ is the nominal blend coefficient, and $\gamma$ is the support-scaled coefficient. Sign alignment resolves normal-direction ambiguity, and the support ratio limits the radar contribution to $\gamma\leq0.35$. For radar point $i$ with world-frame coordinate $\mathbf{p}_{w,i}$, the pose residual is $r_i=\mathbf{n}'^{\mathsf T}\mathbf{p}_{w,i}+d_l$, where $d_l$ is the signed offset of the LiDAR map plane. Radar covariance determines the residual uncertainty:
\begin{equation}
\mathbf{C}_{\mathrm{infl},i}=\frac{\mathbf{C}_{p,i}}{w_{\mathrm{eff},i}^2},\qquad
w_{\mathrm{eff},i}=\max(10^{-3},w_{\mathrm{rad}}q w_i),
\label{eq:ucslam-radar-residual}
\end{equation}
{\raggedright Here, $\mathbf{C}_{p,i}$ and $\mathbf{C}_{\mathrm{infl},i}$ are the Cartesian and inflated covariances of radar point $i$; $w_{\mathrm{eff},i}$ is its effective residual weight; $w_{\mathrm{rad}}$ is the weather-dependent prior; $q$ is the radar self-quality factor in (\ref{eq:ucslam-radar-self-quality}); and $w_i$ is the Doppler static-confidence weight. The floor $10^{-3}$ provides numerical regularization. The active configuration maps \texttt{motion\_thresh}, \texttt{free\_margin}, and \texttt{isolation\_min\_nb} to the motion threshold $\tau_{\mathrm{mot}}$, free-space margin $\mu$, and isolation-count threshold $N_{\mathrm{iso}}$.\par}

RAPR maintains the persistent plane state $(\mathbf{n}_l,d_l,\sigma_l^2)$ from LiDAR and stores $\mathbf{n}'$ in the temporary \texttt{radar\_refined\_normal\_} cache used by pose-residual evaluation. Radar therefore refines the direction of the local residual, while the map normal, plane offset, and plane variance remain LiDAR-derived.

\textbf{Unified Snow-Rejection Policy (USP):} Static radar returns are projected into a $360\times60$ azimuth--elevation grid, and each cell stores the nearest supported surface range $R_{\mathrm{surf}}(a,e)$. For each LiDAR return, the policy first tests whether a range-consistent static radar return supports that surface. This support is a hard veto: a protected return bypasses both motion and free-space rejection. Only unprotected returns proceed to the motion test and, if they survive it, the free-space/isolation test.
\begin{enumerate}
\item \emph{Static-surface protection:} retain a LiDAR point if a radar return in its angular cell has $w_i>0.5$ and differs in range by less than $\tau_d=1.0$~m.
\item \emph{Motion rejection:} for a point not protected by Rule~1, reject it when its radar-associated motion score exceeds $\tau_{\mathrm{mot}}$.
\item \emph{Free-space carving:} for a point neither retained by Rule~1 nor rejected by Rule~2, reject it if it is isolated, $\|\mathbf{p}\|<R_{\mathrm{surf}}(a,e)-\mu$, and its LiDAR-neighborhood count is below $N_{\mathrm{iso}}$.
\end{enumerate}
The priority rule is summarized by
\begin{equation}
\begin{aligned}
P(\ell)&=\mathbb{1}\!\left[\exists i\in\mathcal{A}(\ell):\substack{w_i>0.5,\\|r_i-r_\ell|<\tau_d}\right],\\
M(\ell)&=\mathbb{1}\!\left[m_{\mathrm{best}}(\ell)>\tau_{\mathrm{mot}}\right],\\
F(\ell)&=\mathbb{1}\!\left[r_\ell<R_{\mathrm{surf}}(a,e)-\mu\right],\\
I(\ell)&=\mathbb{1}\!\left[n_{\mathrm{nb}}(\ell)<N_{\mathrm{iso}}\right],\\
\operatorname{reject}(\ell)&=\neg P(\ell)\land\left[M(\ell)\lor\bigl(F(\ell)\land I(\ell)\bigr)\right].
\end{aligned}
\label{eq:ucslam-usp-decision}
\end{equation}
Here, $\ell$ denotes a LiDAR point; $\mathcal{A}(\ell)$ is the set of radar returns in its azimuth--elevation cell; $r_i$ and $r_\ell=\|\mathbf{p}\|$ are the radar and LiDAR ranges; $m_{\mathrm{best}}(\ell)$ is the largest radar-associated motion score in m/s; and $n_{\mathrm{nb}}(\ell)$ is the LiDAR-neighborhood count. The indicator $\mathbb{1}[\cdot]$ is one when its condition is true and zero otherwise. The leading $\neg P(\ell)$ gives static-surface support explicit veto priority over both rejection branches. Here, $a$ and $e$ index azimuth and elevation grid cells, $R_{\mathrm{surf}}(a,e)$ is the nearest supported range in that cell, and $\mu$, $\tau_d$, $\tau_{\mathrm{mot}}$, and $N_{\mathrm{iso}}$ are the free-space margin, range-agreement tolerance, motion threshold, and isolation-count threshold, respectively.

A frame-level guard extends the pointwise policy to scan output. For radar frame $t$, define the support-validity indicator and raw rejection ratio as
\begin{equation}
\begin{aligned}
\nu_t&=\operatorname{median}_{i\in\mathcal{R}_t}|v_{\mathrm{res},i}|,\\
G_t&=\mathbb{1}\!\left[\nu_t\leq\tau_{\mathrm{guard}}\ \land\ \eta_{\mathrm{stat},t}\geq0.10\right],\\
\rho_t&=\frac{N_{\mathrm{rej},t}}{N_{\mathrm{L},t}}.
\end{aligned}
\label{eq:ucslam-frame-guard}
\end{equation}
The output scan is
\begin{equation}
\mathcal{L}^{\mathrm{out}}_t=
\begin{cases}
\mathcal{L}^{\mathrm{in}}_t, & G_t=0\ \text{or}\ \rho_t>\rho_{\max},\\
\{\ell\in\mathcal{L}^{\mathrm{in}}_t:\operatorname{reject}(\ell)=0\}, & \text{otherwise},
\end{cases}
\label{eq:ucslam-scan-guard}
\end{equation}
Here, $\mathcal{R}_t$ is the set of valid radar returns in frame $t$, $\nu_t$ is the median absolute Doppler residual, $\eta_{\mathrm{stat},t}$ is their static-return fraction, $N_{\mathrm{rej},t}$ is the number of LiDAR points selected for rejection, and $N_{\mathrm{L},t}$ is the input LiDAR point count. The Doppler-residual threshold $\tau_{\mathrm{guard}}$ is 2.5~m/s normally and 4.0~m/s when multiple vehicles are detected; $\rho_{\max}=0.5$. The isolation count $N_{\mathrm{iso}}$ is 4 in rain, 3 in snow or cloudy scenes, and 5 with multiple vehicles. Scans with weak radar support or excessive point rejection are passed through unchanged.

\subsection{Visual Tracking Recovery by Observation Appending}

\begin{figure}[!t]
    \centering
    \includegraphics[width=\columnwidth]{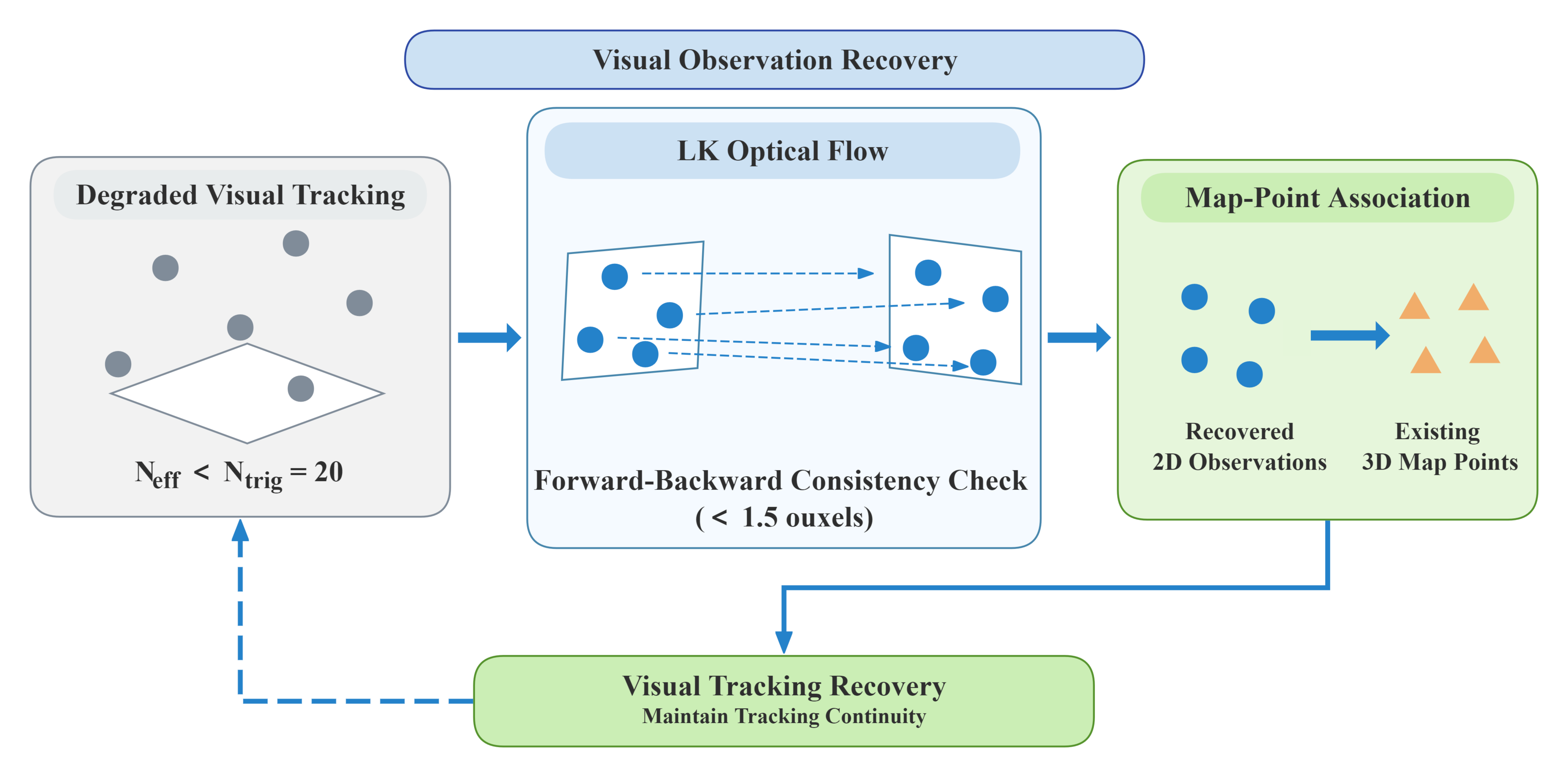}
    \caption{Principle of the RGB visual-tracking and observation-recovery method.}
    \label{fig:visual-tracking-recovery}
\end{figure}

When direct visual tracking weakens, including in low illumination, the recovery module is triggered on the active RGB or colorized-IR stream. The latest valid VLM illumination label selects RGB imagery under normal illumination or IR imagery in low-light scenes. The VLM classifies weather and scene conditions from RGB images at \texttt{/color}; IR images are colorized for the visual front end, which performs direct image-to-map tracking. A new illumination label updates the active SLAM image source. When the number of effective direct-method points falls below $N_{\mathrm{trig}}=20$, sparse Lucas--Kanade (LK) optical flow recovers tracks from the preceding frame. A track is accepted when the forward--backward consistency error satisfies
\begin{equation}
\|\mathbf{p}_{k}^{t-1}-\mathbf{p}_{k}^{\mathrm{back}}\|_2<1.5~\mathrm{pixels}.
\label{eq:ucslam-lk-check}
\end{equation}
Here, $k$ indexes a tracked feature, $t$ is the current frame index, $\mathbf{p}_{k}^{t-1}$ is its image coordinate in the preceding frame, and $\mathbf{p}_{k}^{\mathrm{back}}$ is the coordinate obtained by tracking the current-frame feature backward to the preceding frame. The $\ell_2$ norm measures forward--backward image-coordinate error, which must be below $1.5$ pixels. The observation-append strategy associates each recovered image measurement with an existing map point $\mathbf{P}_k$ and adds an image observation:
\begin{equation}
\mathcal{O}(\mathbf{P}_k)\leftarrow\mathcal{O}(\mathbf{P}_k)\cup\{(\mathbf{p}_k^t,t)\},\qquad
\mathbf{P}_k^{w}\text{ remains unchanged}.
\label{eq:ucslam-observation-append}
\end{equation}
Here, $\mathcal{O}(\mathbf{P}_k)$ is the set of image observations associated with map point $\mathbf{P}_k$, $\mathbf{p}_k^t$ is the recovered image coordinate in frame $t$, and $\mathbf{P}_k^w$ is the point's world-frame position, which is not changed by appending the observation. The recovery step appends image observations to existing map points. The implementation uses up to 400 recovered features, a $21\times21$-pixel LK window, and three pyramid levels. The visual tracking and recovery procedure for RGB input is illustrated in Fig.~\ref{fig:visual-tracking-recovery}.

\begin{table}[!b]
\caption{Weather-Dependent Radar/LiDAR Settings}
\label{tab:weather-settings}
\centering
\footnotesize
\setlength{\tabcolsep}{3pt}
\begin{tabular}{@{}>{\raggedright\arraybackslash}p{0.65in}>{\raggedright\arraybackslash}p{0.52in}>{\raggedright\arraybackslash}p{2.0in}@{}}
\toprule
Condition & Switches & Other settings \\
\midrule
Sunny & Off & \texttt{weather\_condition}=1; dynamic-point rejection off. \\
Rainy & On & \texttt{weather\_condition}=2; \texttt{free\_margin}=1.1, \texttt{motion\_thresh}=0.9, \texttt{isolation\_min\_nb}=4; dynamic-point threshold 0.9. \\
Snowy & On & \texttt{weather\_condition}=3; \texttt{free\_margin}=0.8, \texttt{motion\_thresh}=0.5, \texttt{isolation\_min\_nb}=3; dynamic-point threshold 0.5. \\
\bottomrule
\end{tabular}
\par\smallskip\footnotesize\raggedright Switches: \texttt{radar\_fusion}, \texttt{usp}, \texttt{radar\_snow\_reject}, and \texttt{radar\_adaptive}.
\end{table}
\subsection{IMU Spike Suppression and Uncertainty Reweighting}

The IMU spike-suppression module passes measurements directly when their change is within a gate and clips the increment when an isolated spike is detected. For either an accelerometer or gyroscope channel $\mathbf{x}_k$, the update is
\begin{equation}
\hat{\mathbf{x}}_k=
\begin{cases}
\mathbf{x}_k, & \|\mathbf{x}_k-\hat{\mathbf{x}}_{k-1}\|_2\leq g_{\mathrm{spike}},\\
\hat{\mathbf{x}}_{k-1}+\operatorname{clip}(\boldsymbol{\delta}_{k-1},g_{\mathrm{spike}}), & \text{otherwise},
\end{cases}
\label{eq:ucslam-imu-spike}
\end{equation}
Here, $k$ indexes IMU samples; $\mathbf{x}_k$ is the current accelerometer or gyroscope measurement vector; $\hat{\mathbf{x}}_k$ is its filtered value, with $\hat{\mathbf{x}}_{k-1}$ denoting the preceding filtered value; $\boldsymbol{\delta}_{k-1}$ is the increment used by the implementation from the preceding sample; and $g_{\mathrm{spike}}$ is the channel-specific spike gate. The $\ell_2$ norm measures the change from the previous filtered sample. In $\operatorname{clip}(\mathbf{u},g)=\mathbf{u}\min(1,g/\|\mathbf{u}\|_2)$, $\mathbf{u}$ is the increment vector and $g$ is the clipping magnitude; clipping preserves the vector direction while limiting its norm to $g$. Accelerometer and gyroscope channels use independent gates, and their first samples initialize the filter state, preserving the initial accelerometer gravity measurement. Gate values follow the implementation settings.
Weather-mode settings and the selected DIDLM and NTU4DRadLM evaluation sequences are summarized in Tables~\ref{tab:weather-settings} and~\ref{tab:datasets-used}, respectively.
\begin{table}[!t]
\caption{Sequences Used for Quantitative Evaluation}
\label{tab:datasets-used}
\centering
\footnotesize
\setlength{\tabcolsep}{4pt}
\begin{tabular}{lcccc}
\toprule
Sequence & Distance (m) & Duration (s) & Speed (km/h) & Road \\
\midrule
\texttt{H-B-SU-D} & 158 & 29 & 20 & bumpy \\
\texttt{H-B-R-D} & 190 & 31 & 22 & bumpy \\
\texttt{H-B-SN-D} & 607 & 128 & 17 & bumpy \\
\texttt{H-BS-SU-D} & 2386 & 314 & 27 & bumps \\
\texttt{H-BS-SU-N} & 2325 & 352 & 24 & bumps \\
\texttt{H-BS-R-D} & 2410 & 288 & 30 & bumps \\
\texttt{H-BS-R-N*} & 2358 & 335 & 25 & bumps \\
\texttt{H-BS-R-N2} & 1483 & 141 & 38 & bumps \\
\texttt{H-BS-SN-D} & 2324 & 362 & 23 & bumps \\
\texttt{H-BS-SN-N} & 2337 & 347 & 24 & bumps \\
\texttt{L-B-SU-D} & 161 & 233 & 3 & bumpy \\
\texttt{L-B-SU-N} & 225 & 290 & 3 & bumpy \\
\texttt{L-NB-SU-D} & 377 & 585 & 2 & normal \\
\texttt{L-NB-SU-N*} & 344 & 386 & 3 & normal \\
\midrule
\texttt{loop1\_1} & 5158 & 2934 & 6 & normal \\
\texttt{loop1\_2} & 3527 & 664 & 19 & normal \\
\texttt{loop2\_2} & 1403 & 311 & 16 & normal \\
\texttt{loop2\_3} & 1817 & 405 & 16 & normal \\
\texttt{loop3\_0} & 1997 & 304 & 24 & normal \\
\texttt{loop3\_2} & 33 & 8 & 15 & normal \\
\bottomrule
\end{tabular}

\par\smallskip\footnotesize\raggedright
H: high-speed, passenger-car-mounted platform; L: low-speed, platform-as-mobile-base; SU: sunny weather, SN: snowy weather, R: rainy weather, B: bumpy roads, BS: speed bumps, NB: non-bumpy roads, D: daytime, and N: nighttime. * marks completely dark sequences.
\end{table}
On a bumpy road, the IMU process-noise parameters increase from the baseline $\mathrm{acc\_cov}=\mathrm{gyr\_cov}=0.00223$ to $0.02$ for both channels (approximately a ninefold increase), reducing confidence in inertial propagation under impacts. The resulting process noise updates the EKF prior covariance used in subsequent measurement updates.

\subsection{Weather- and Scene-Adaptive Parameter Schedule}

The VLM jointly classifies weather, road, illumination, and traffic from one RGB query; these labels coordinate settings across radar, LiDAR, inertial, and image streams. The measured end-to-end Doubao API latency, including network transmission and inference, is approximately 5~s, and requests are scheduled at the same interval. These scene labels provide supervisory inputs at a slower rate than the sensor measurements.

Radar--LiDAR processing and IMU spike gating continue at sensor rate using the active settings while API requests run asynchronously alongside SLAM. Each valid VLM prediction updates the corresponding discrete settings, and the four radar/LiDAR switches share a common state. The scene-dependent settings are summarized in Table~\ref{tab:weather-settings}. Weather-Adaptive Radar Weighting (WARW) combines the scene-level weather prior with a frame-level estimate of radar support quality. Let $N_{\mathrm{stat}}$ and $N_{\mathrm{valid}}$ denote the numbers of static and valid radar returns in a frame; their ratio and the resulting self-quality factor are
\begin{equation}
\begin{aligned}
\eta_{\mathrm{stat}}&=\begin{cases}
N_{\mathrm{stat}}/N_{\mathrm{valid}}, & N_{\mathrm{valid}}>0,\\
0, & N_{\mathrm{valid}}=0,
\end{cases}\\
\xi&=\frac{\eta_{\mathrm{stat}}-q_{\min}}{1-q_{\min}},\qquad
q=\min(1,\max(0,\xi)).
\end{aligned}
\label{eq:ucslam-radar-self-quality}
\end{equation}
Here, $\eta_{\mathrm{stat}}\in[0,1]$ is the static-return fraction, $q_{\min}\in[0,1)$ is the configured minimum fraction for radar support, $\xi$ is the normalized excess static support, and $q\in[0,1]$ is the radar self-quality factor. Above $q_{\min}$, $q$ increases linearly to one; at or below $q_{\min}$, $q=0$ and the effective weight in (\ref{eq:ucslam-radar-residual}) reaches its numerical floor. This closes the reliability path: static-return evidence sets $q$, $q$ scales radar residual covariance, and RAPR supplies the residual normal while preserving the LiDAR map state. Weather-prior and geometric-degeneracy weights remain separate factors.

\section{Experimental Validation}
\subsection{Datasets}
\label{subsubsec:datasets}

Quantitative trajectory evaluation uses 14 selected DIDLM sequences spanning nighttime, precipitation, and bumpy-road conditions, together with six regular-scene NTU4DRadLM sequences \cite{b32,b33}. Table~\ref{tab:datasets-used} lists the sequences used for evaluation.

\subsection{Experimental Platform and Data Acquisition}
\begin{figure}[!t]
    \centering
    \includegraphics[width=0.8\columnwidth]{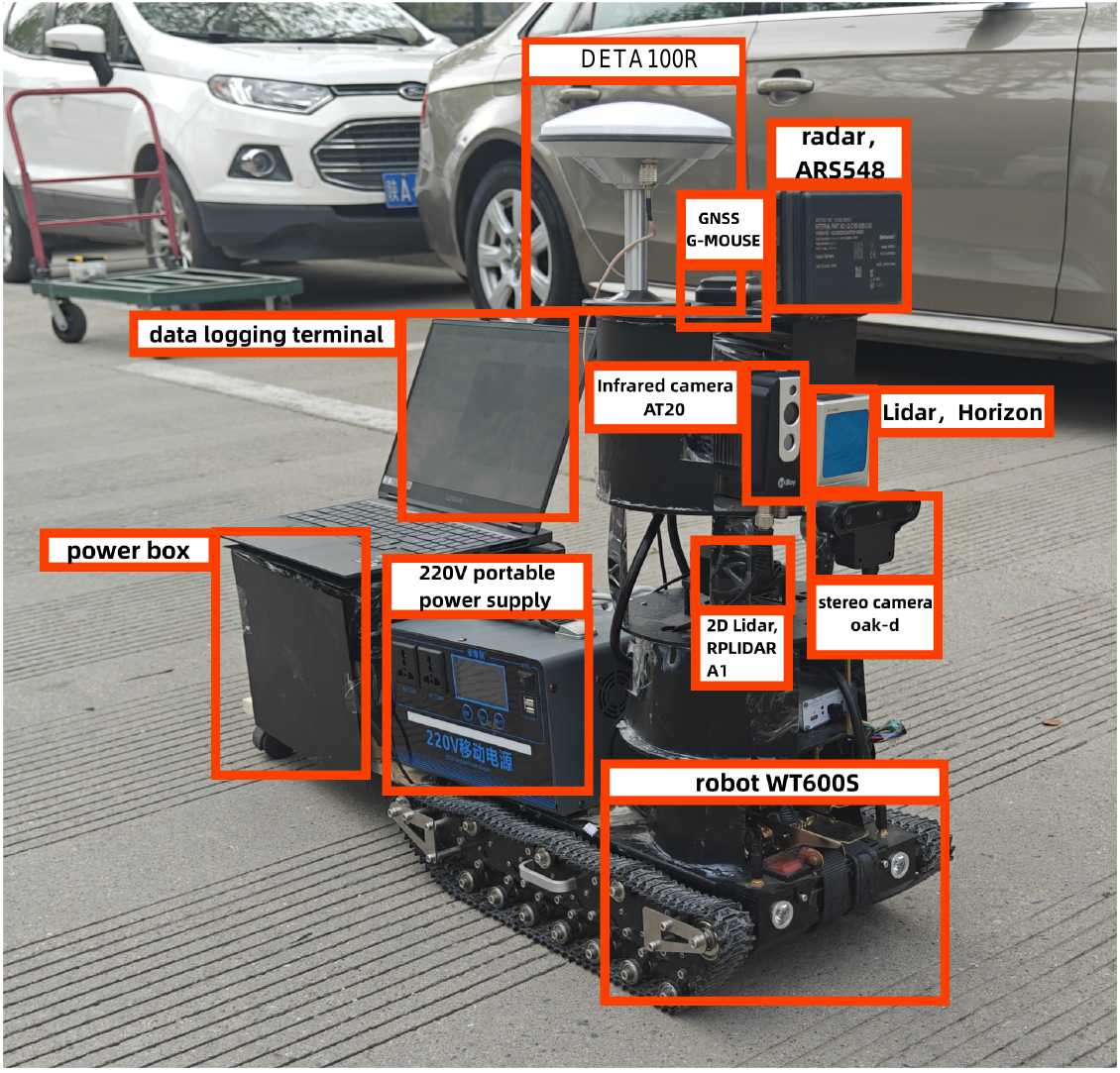}
    \caption{DIDLM data-acquisition platform.}
    \label{fig:platform-setup}
\end{figure}

DIDLM was collected using a five-tier platform, with H sequences acquired using sensors mounted on a passenger car and L sequences acquired using a mobile-base configuration. The platform records RGB/IR, depth, LiDAR, 4-D radar, and IMU data; UC-SLAM uses all streams except depth. The dataset spans the weather, illumination, and road conditions listed in Table~\ref{tab:datasets-used}. The platform is shown in Fig.~\ref{fig:platform-setup}; spatial calibration, topic contents, and detailed sensor specifications are provided in~\cite{b32}.
\subsection{Experimental Design}
The evaluation covers trajectory accuracy, mapping, and processing time. DIDLM tests individual and compound degradations across passenger-car and mobile-base configurations; NTU4DRadLM provides regular-scene trajectory evaluation. VINS-Mono, LIO-SAM, R3LIVE, and Fast-LiVO2 use sequence-specific sensor and calibration settings.

\textbf{Trajectory evaluation:} Translational absolute pose error (APE) and relative pose error (RPE) are computed using the evo evaluation toolkit \cite{b35}. Estimated and ground-truth poses are associated by timestamp with a maximum difference of 0.05~s. Translational-error RMSE is reported in meters. Each table average is the arithmetic mean of the per-sequence RMSE values for the corresponding dataset or subset; sequences without a valid result (marked ``x'' or ``-'') are excluded from that method's average.

\begin{figure*}[!t]
    \centering
    \subfloat[H-BS-SU-D]{\includegraphics[width=0.24\textwidth]{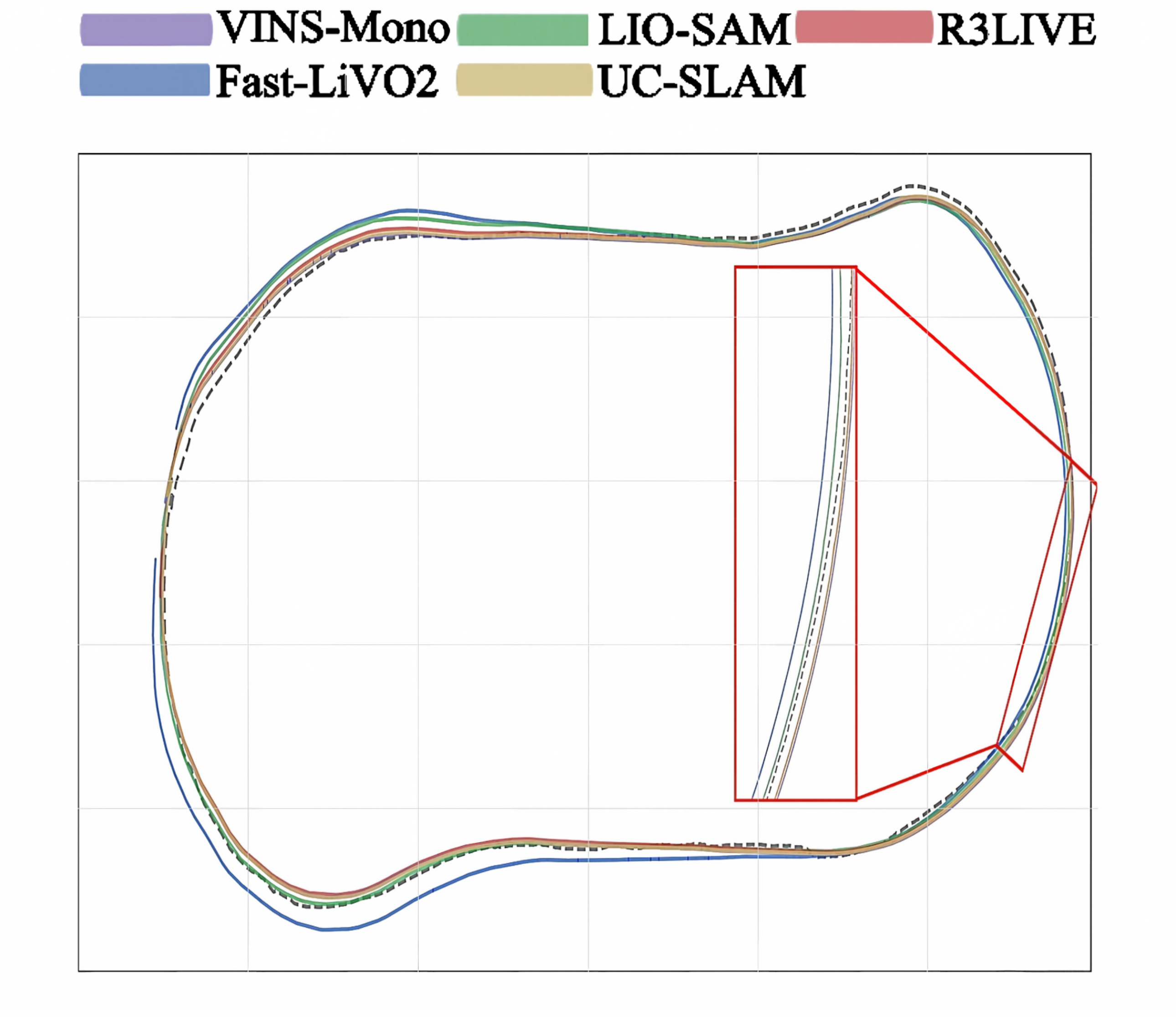}}\hfill
    \subfloat[H-B-R-D]{\includegraphics[width=0.24\textwidth]{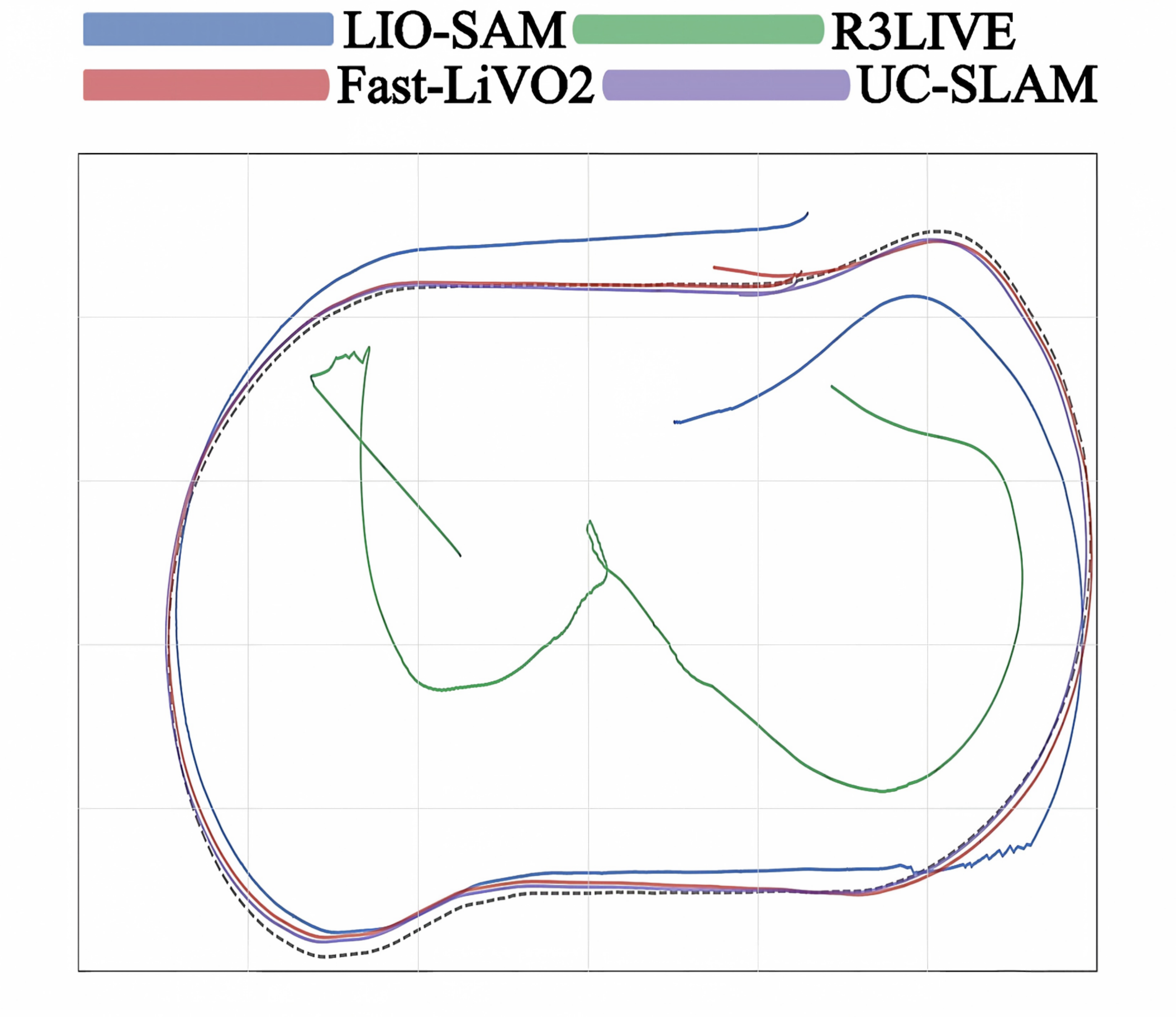}}\hfill
    \subfloat[H-BS-SN-N]{\includegraphics[width=0.24\textwidth]{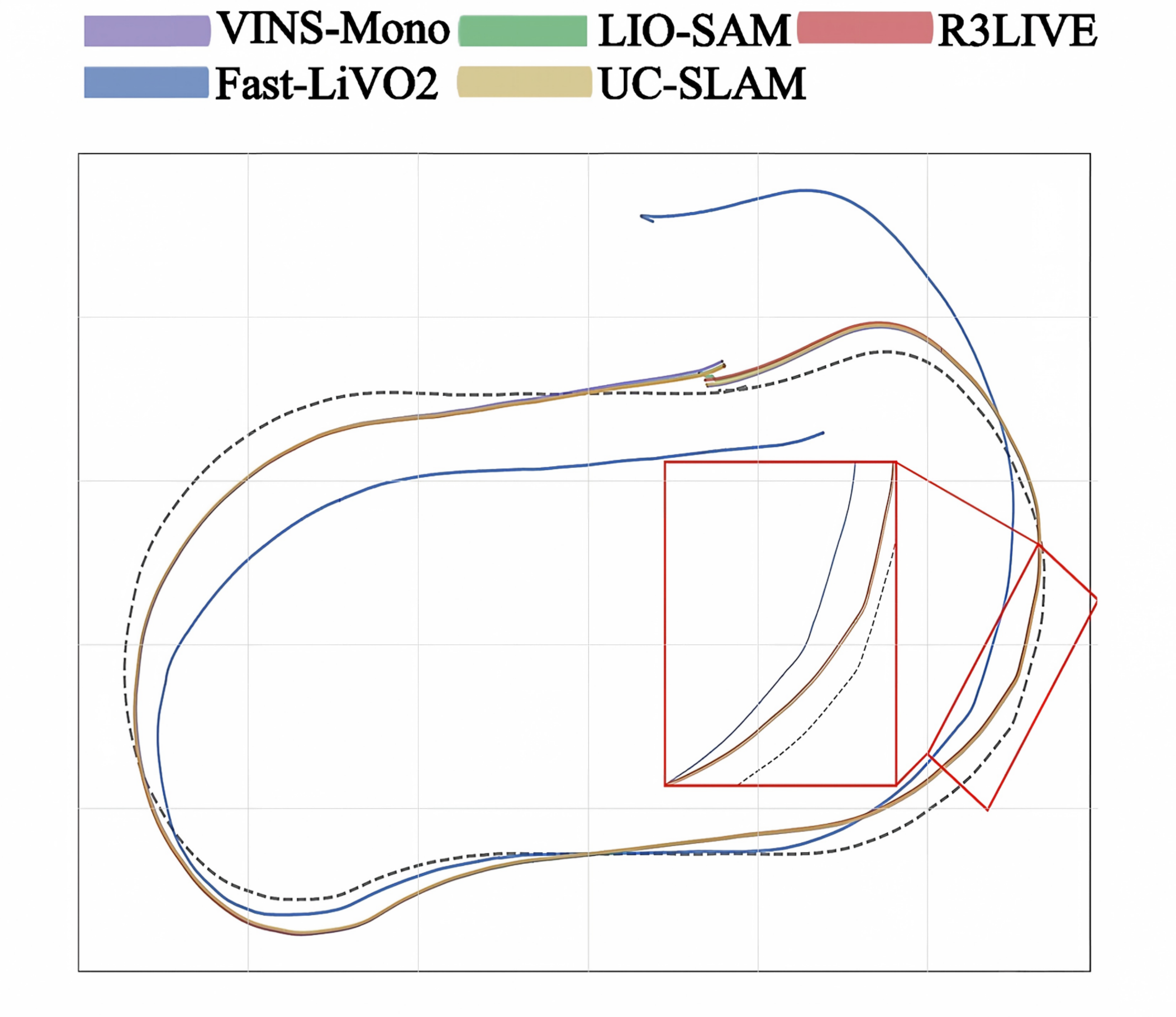}}\hfill
    \subfloat[L-NB-SU-N*]{\includegraphics[width=0.24\textwidth]{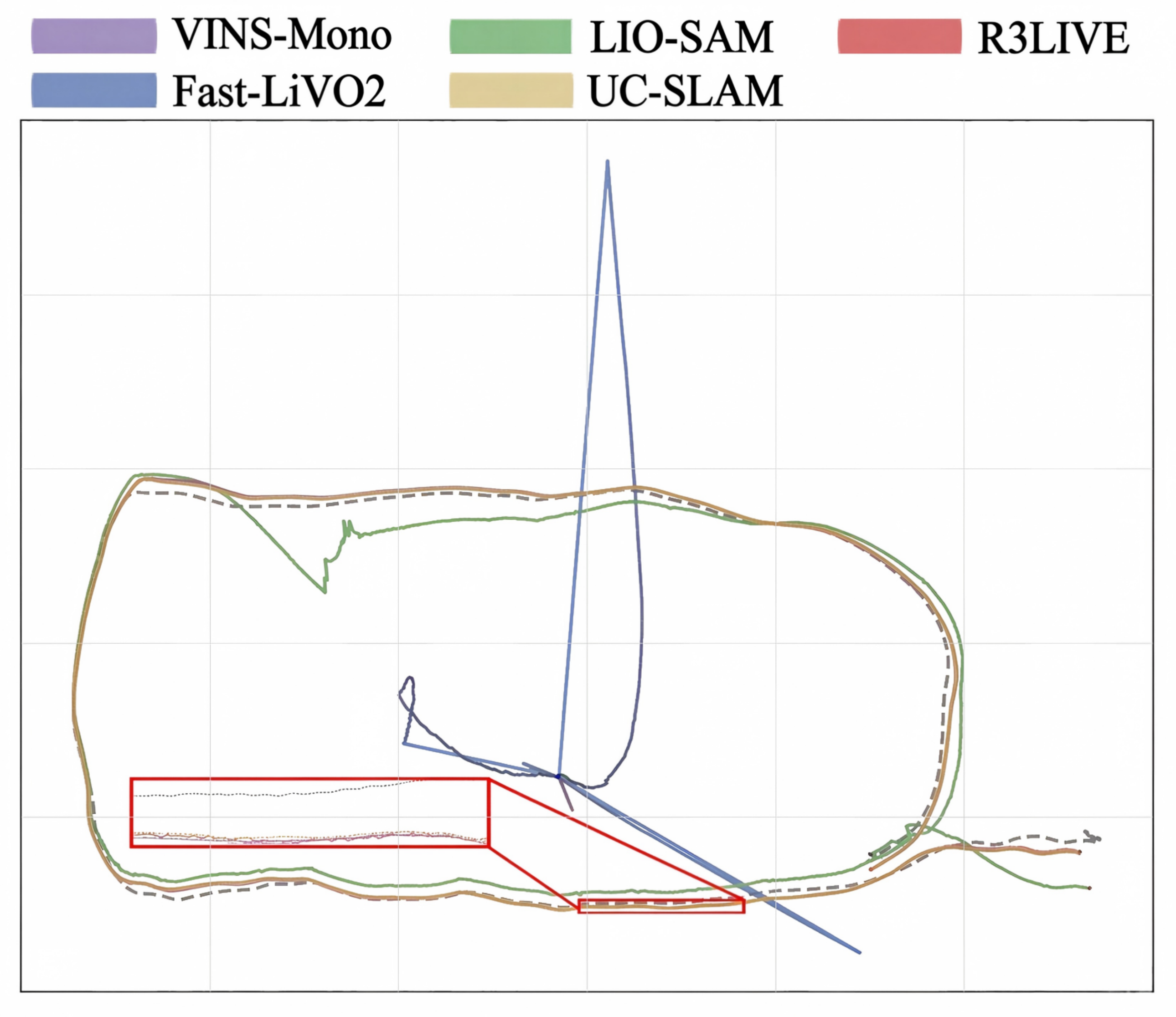}}
    \caption{Representative ground-truth and estimated trajectories on four DIDLM sequences. The legends identify GT and the available method trajectories.}
    \label{fig:trajectory-comparison}
\end{figure*}

\subsection{Evaluation and Results}

\begin{table*}[!b]
\caption{Translational ATE/RPE RMSE on Selected DIDLM Sequences (m)}
\label{tab:didlm-ate-rpe-comparison}
\centering
\begin{tabular*}{\textwidth}{@{\extracolsep{\fill}}l*{10}{c}@{}}
\toprule
Sequence & \multicolumn{2}{c}{VINS-Mono} & \multicolumn{2}{c}{LIO-SAM} & \multicolumn{2}{c}{R3LIVE} & \multicolumn{2}{c}{Fast-LiVO2} & \multicolumn{2}{c}{UC-SLAM (ours)}\\
 & ATE & RPE & ATE & RPE & ATE & RPE & ATE & RPE & ATE & RPE\\
\midrule
H-BS-SU-D & 21.41 & \underline{1.30} & 18.39 & 1.75 & 14.13 & 1.34 & \underline{11.67} & \textbf{1.26} & \textbf{11.55} & \textbf{1.26}\\
H-BS-SU-N & x & x & 12.32 & 1.34 & 9.64 & \underline{1.13} & \underline{9.15} & \textbf{1.12} & \textbf{9.07} & \underline{1.13}\\
H-BS-R-D & x & x & 58.45 & 1.63 & 209.65 & \textbf{1.28} & \underline{10.27} & \underline{1.39} & \textbf{9.10} & 1.41\\
H-BS-R-N* & 14.46 & \textbf{1.14} & 15.45 & 1.51 & 53.25 & \underline{1.16} & \underline{11.20} & 1.17 & \textbf{9.84} & 1.18\\
H-BS-R-N2 & x & x & 4.20 & 1.91 & 39.80 & \textbf{1.76} & \underline{3.75} & \underline{1.84} & \textbf{3.18} & 1.90\\
H-BS-SN-D & 60.23 & \textbf{0.98} & 35.65 & 1.22 & \textbf{22.28} & 1.00 & 29.14 & \underline{0.99} & \underline{23.89} & \textbf{0.98}\\
H-BS-SN-N & 89.86 & 1.11 & 28.15 & 1.38 & 26.96 & \textbf{1.02} & \textbf{26.87} & \underline{1.06} & \underline{26.89} & 1.07\\
\midrule
Average & 46.49 & \textbf{1.13} & 24.66 & 1.53 & 53.67 & \underline{1.24} & \underline{14.58} & 1.26 & \textbf{13.36} & 1.28\\
\bottomrule
\end{tabular*}
\par\smallskip\footnotesize\raggedright
Boldface marks the best value and underlining marks the second-best value for each metric in each row; ties share the same emphasis. ``x'' denotes no valid estimate. Averages are arithmetic means of available per-sequence RMSE values for the seven sequences shown.
\end{table*}

\begin{figure}[htbp]
    \centering
    \includegraphics[width=\columnwidth]{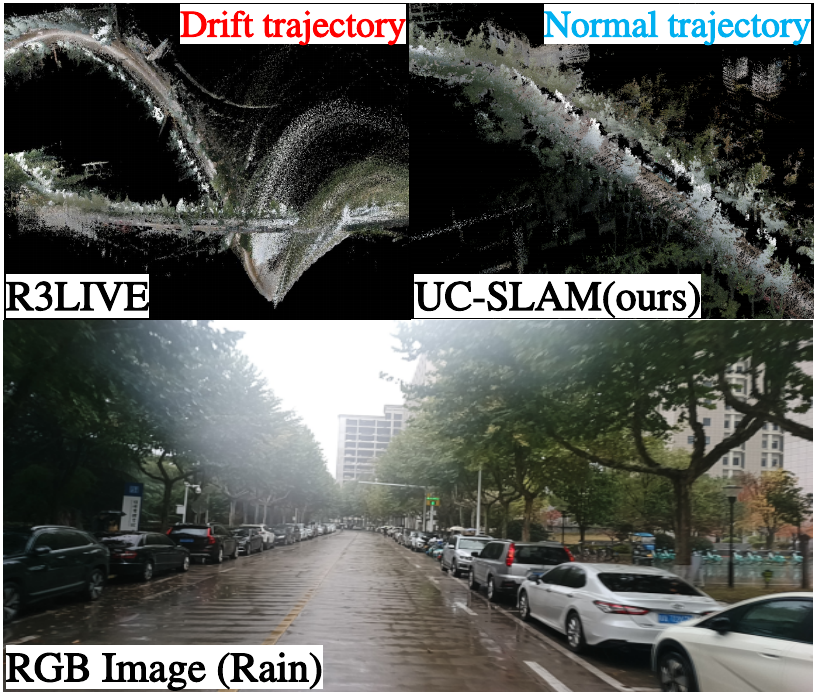}
    \caption{Rainy-scene mapping comparison between R3LIVE and UC-SLAM.}
    \label{fig:mapping-rainy-comparison}
\end{figure}
The recorded data are processed offline on a workstation running Ubuntu 20.04 and ROS 1, equipped with a 13th Gen Intel\textsuperscript{\textregistered} Core\textsuperscript{\texttrademark} i9-13900K processor and an NVIDIA RTX 3090 GPU.

Tables~\ref{tab:didlm-ate-rpe-comparison} and~\ref{tab:ntu-ate-rpe-comparison} report the trajectory metrics.
\textbf{Aggregate DIDLM localization:} Across the 14 selected sequences, UC-SLAM reduces mean translational ATE RMSE by 75.0\% relative to R3LIVE and 15.7\% relative to Fast-LiVO2. Its mean RPE RMSE is 0.87~m, compared with 0.88~m for R3LIVE and 0.86~m for Fast-LiVO2. UC-SLAM achieves the lowest or tied-lowest ATE among methods with valid results in 11 of the 14 sequences. The principal measured gain is in accumulated trajectory accuracy; short-horizon relative-pose accuracy remains comparable to Fast-LiVO2.

Across the seven rainy and snowy sequences, mean ATE RMSE is 11.61~m for UC-SLAM, compared with 23.02~m for LIO-SAM, 57.86~m for R3LIVE, and 14.40~m for Fast-LiVO2, corresponding to reductions of 49.6\%, 79.9\%, and 19.4\%. On \texttt{H-B-SN-D}, UC-SLAM reduces ATE from 17.23 to 7.50~m relative to Fast-LiVO2; on the compound snow-and-speed-bump sequence \texttt{H-BS-SN-D}, it reduces ATE from 29.14 to 23.89~m. On rainy \texttt{H-BS-R-D}, ATE decreases from 10.27 to 7.70~m. Mean RPE RMSE for this subset is 1.20~m for UC-SLAM and 1.18~m for Fast-LiVO2.

For the 12 sequences labeled as bumpy or speed-bump roads (B/BS), mean ATE RMSE is 8.88~m for UC-SLAM, versus 16.42~m for LIO-SAM, 36.22~m for R3LIVE, and 10.57~m for Fast-LiVO2. These values correspond to reductions of 45.9\%, 75.5\%, and 15.9\%, respectively. On the rainy speed-bump sequence \texttt{H-BS-R-D}, UC-SLAM obtains 7.70~m compared with 10.27~m for Fast-LiVO2. On the low-speed mobile-base sequence \texttt{L-B-SU-D}, UC-SLAM obtains 2.08~m and Fast-LiVO2 obtains 2.06~m; their results on \texttt{L-B-SU-N} are also close. Mean RPE RMSE over the bumpy-road subset is 1.00~m for UC-SLAM and 0.98~m for Fast-LiVO2.

\begin{figure}[!htbp]
    \centering
    \includegraphics[width=0.47\columnwidth,height=0.30\columnwidth]{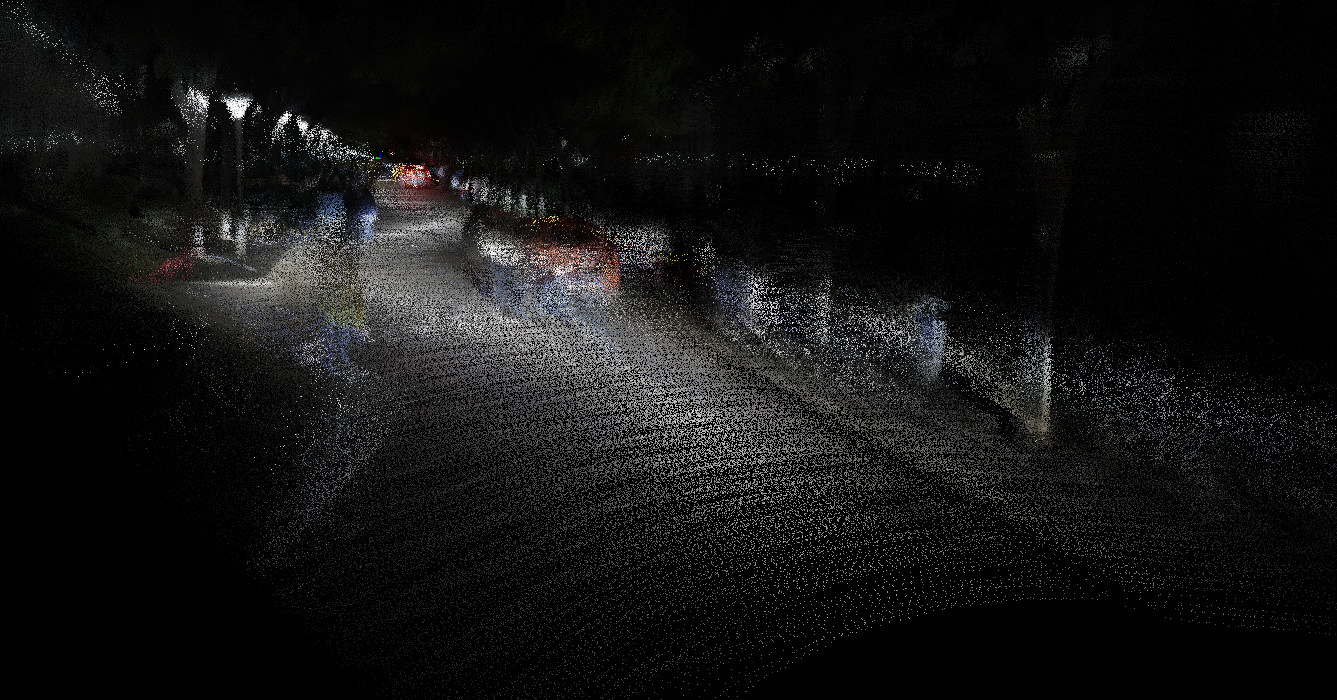}\includegraphics[width=0.47\columnwidth,height=0.30\columnwidth]{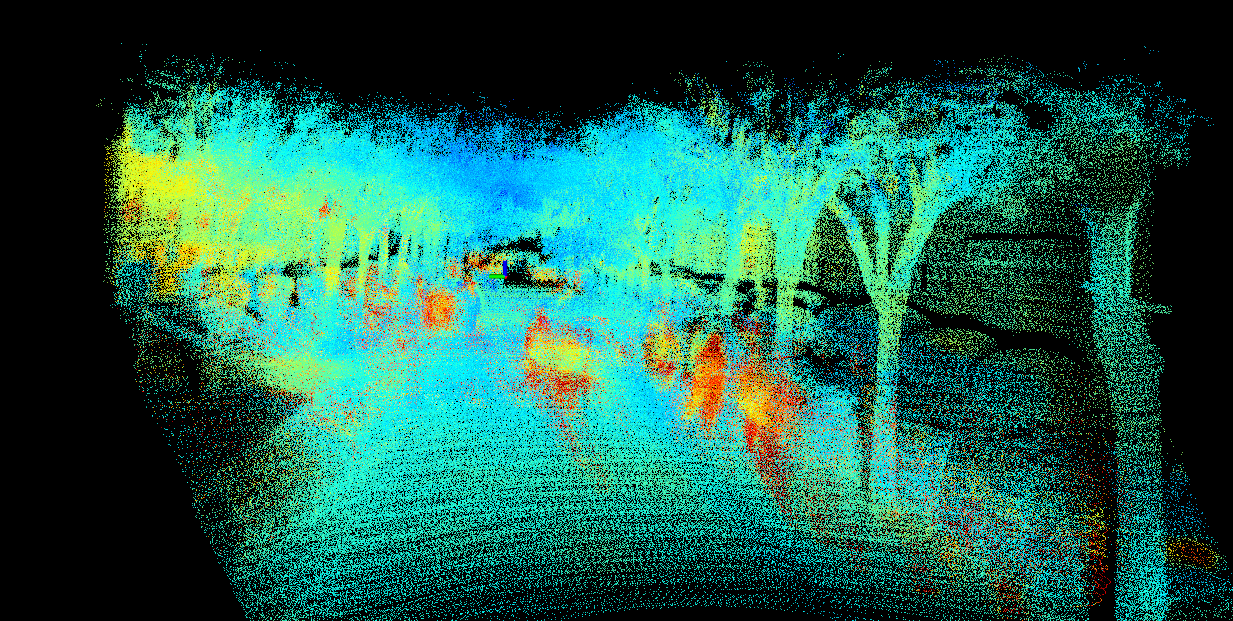}\\[-0.4ex]
    \includegraphics[width=0.47\columnwidth,height=0.30\columnwidth]{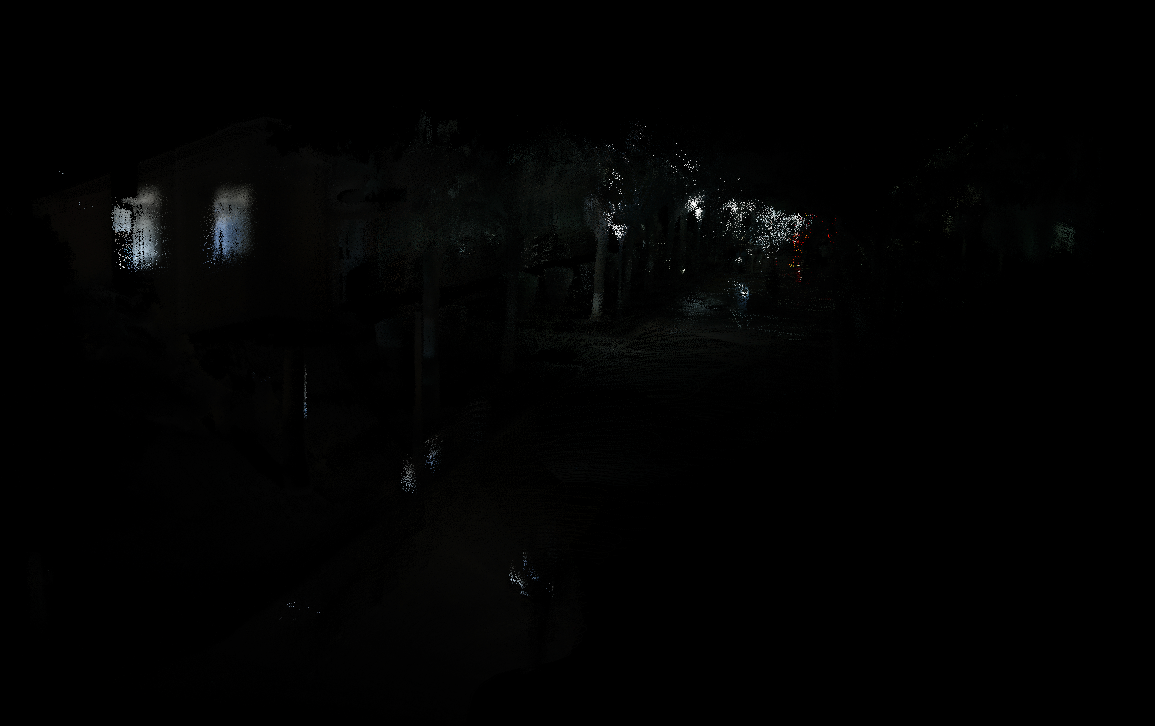}\includegraphics[width=0.47\columnwidth,height=0.30\columnwidth]{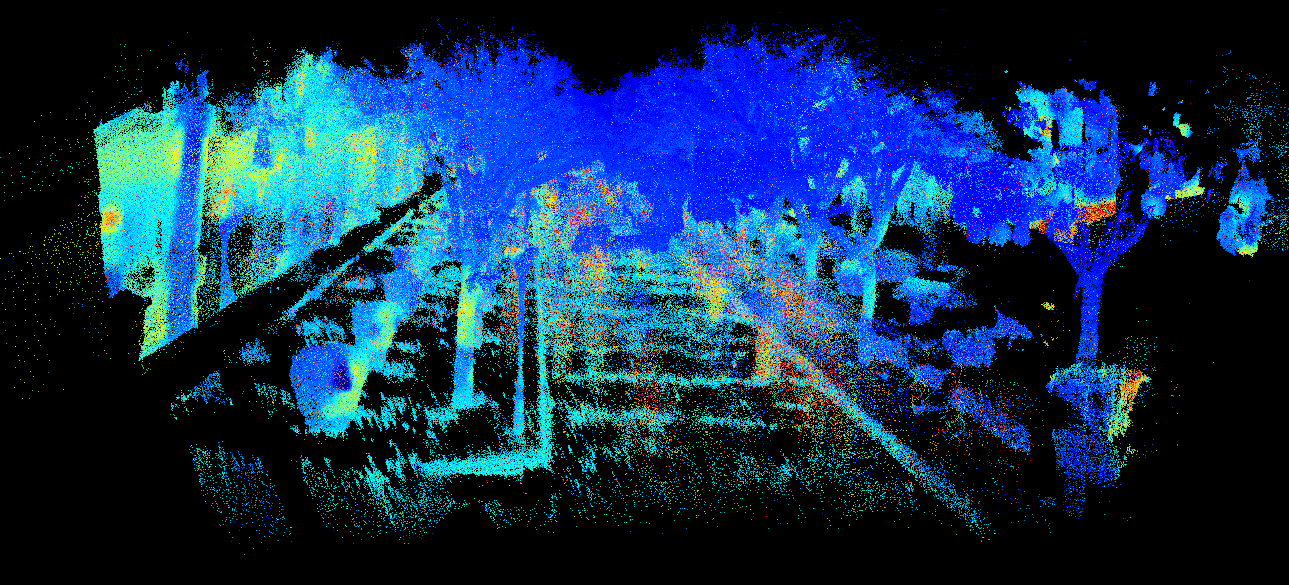}
    \caption{Mapping results in two nighttime scenes. The left column shows Fast-LiVO2 maps generated with RGB imagery; the right column shows UC-SLAM maps generated after environment-adaptive switching to infrared (IR) imagery.}
    \label{fig:mapping-ir-comparison}
\end{figure}

For the six nighttime sequences, mean ATE RMSE is 8.90~m for UC-SLAM, compared with 11.01~m for LIO-SAM, 22.36~m for R3LIVE, and 9.25~m for Fast-LiVO2, corresponding to reductions of 19.2\%, 60.2\%, and 3.7\%. UC-SLAM has lower ATE than Fast-LiVO2 in five of the six sequences; on \texttt{H-BS-R-N2}, ATE decreases from 3.75 to 3.18~m. The RGB-to-IR transition is illustrated in Fig.~\ref{fig:mapping-ir-comparison}. Mean RPE RMSE for the nighttime subset is 0.93~m for UC-SLAM and 0.91~m for Fast-LiVO2. The subset includes mixed weather and road conditions alongside low illumination.

The rainy-scene map comparison complements the trajectory metrics: UC-SLAM shows fewer isolated LiDAR returns while retaining road and scene structure (Fig.~\ref{fig:mapping-rainy-comparison}).

\begin{table*}[!t]
\caption{Translational ATE/RPE RMSE on NTU4DRadLM (m)}
\label{tab:ntu-ate-rpe-comparison}
\centering
\begin{tabular*}{\textwidth}{@{\extracolsep{\fill}}l*{8}{c}@{}}
\toprule
Sequence & \multicolumn{2}{c}{LIO-SAM} & \multicolumn{2}{c}{R3LIVE} & \multicolumn{2}{c}{Fast-LiVO2} & \multicolumn{2}{c}{UC-SLAM (ours)}\\
 & ATE & RPE & ATE & RPE & ATE & RPE & ATE & RPE\\
\midrule
loop1\_1 & 7.51 & 1.17 & \textbf{5.59} & 0.96 & \underline{6.45} & \underline{0.58} & 6.57 & \textbf{0.56}\\
loop1\_2 & 7.24 & 0.44 & 7.69 & 0.44 & \textbf{7.11} & \underline{0.30} & \underline{7.18} & \textbf{0.28}\\
loop2\_2 & 5.92 & 0.91 & 4.81 & 0.89 & \textbf{4.45} & \textbf{0.49} & \underline{4.75} & \underline{0.50}\\
loop2\_3 & \textbf{0.99} & 0.63 & 1.28 & 0.45 & 1.26 & \underline{0.41} & \underline{1.13} & \textbf{0.24}\\
loop3\_0 & 3.48 & 1.25 & \textbf{3.18} & 1.18 & 3.41 & \underline{0.60} & \underline{3.27} & \textbf{0.59}\\
loop3\_2 & \textbf{0.24} & 0.83 & 1.87 & 2.29 & 1.04 & \underline{0.43} & \underline{0.93} & \textbf{0.39}\\
\midrule
Average & 4.23 & 0.87 & 4.07 & 1.03 & \textbf{3.95} & \underline{0.47} & \underline{3.97} & \textbf{0.43}\\
\bottomrule
\end{tabular*}
\par\smallskip\footnotesize\raggedright
Boldface marks the best value and underlining marks the second-best value for each metric in each row; ties share the same emphasis. Averages exclude sequences without valid results for the corresponding method.
\end{table*}
On regular-scene NTU4DRadLM sequences, UC-SLAM's mean ATE is 3.97~m and Fast-LiVO2's is 3.95~m; mean RPE is 0.43~m for UC-SLAM and 0.47~m for Fast-LiVO2. UC-SLAM records the lowest RPE on five of six sequences and the second-lowest ATE on three sequences. Per-sequence values appear in Table~\ref{tab:ntu-ate-rpe-comparison}.
\textbf{Runtime analysis:} Average per-frame processing times for the odometry and visual branches are summarized in Table~\ref{tab:runtime-comparison}.
\begin{table}[!htbp]
\caption{Average Processing Time per Frame (s)}
    \label{tab:runtime-comparison}
    \centering
    \resizebox{\columnwidth}{!}{%
    \begin{tabular}{lcc}
\toprule
Method & LIO/LRIO & VIO/IIO\\
\midrule
VINS-Mono & -- & 0.01529\\
LIO-SAM & 0.07352 & --\\
R3LIVE & 0.01536 & 0.04361\\
Fast-LiVO2 & 0.01337 & \underline{0.00472}\\
UC-SLAM (RGB) (ours) & \textbf{0.01034} & 0.00638\\
UC-SLAM (IR) (ours) & \underline{0.01049} & \textbf{0.00026}\\
\bottomrule
    \end{tabular}%
    }

    \par\smallskip\footnotesize\raggedright
    LIO/LRIO denote LiDAR-inertial and LiDAR-radar-inertial odometry; VIO/IIO denote visual-inertial and image-inertial odometry. Boldface marks the best value and underlining marks the second-best value within each timing group.
\end{table}
The UC-SLAM odometry branch requires 0.01034~s with RGB and 0.01049~s with IR per frame. The RGB odometry time is 22.7\% lower than Fast-LiVO2 (0.01337~s) and 85.9\% lower than LIO-SAM (0.07352~s); the IR result is similar. The UC-SLAM RGB visual branch requires 0.00638~s per frame, while the IR image-inertial branch requires 0.00026~s. VLM API requests run asynchronously alongside SLAM, and the reported times measure SLAM-branch processing.

\section{Conclusion}
This paper presents UC-SLAM, an environment-adaptive multisensor SLAM system whose core radar--LiDAR contributions are USP, RAPR, and WARW. USP gives range-consistent static radar support veto priority in a pointwise rejection tree and combines that decision with scan-level support and rejection-rate guards. RAPR uses a support-weighted PCA radar normal in pose residuals while maintaining LiDAR-derived map-plane parameters. WARW scales radar residual influence using both the weather prior and a self-quality factor derived from the static-return ratio. On 14 selected DIDLM sequences, UC-SLAM achieves a mean translational ATE RMSE of 7.86~m versus 9.32~m for Fast-LiVO2; on six regular-scene NTU4DRadLM sequences, it records a mean RPE RMSE of 0.43~m versus 0.47~m. These results characterize the integrated system across adverse and regular operating conditions.

\makeatletter
\def\@IEEEBIOskipN{1\baselineskip}
\makeatother

\begin{IEEEbiography}[{\includegraphics[width=1in,height=1.25in,clip,keepaspectratio]{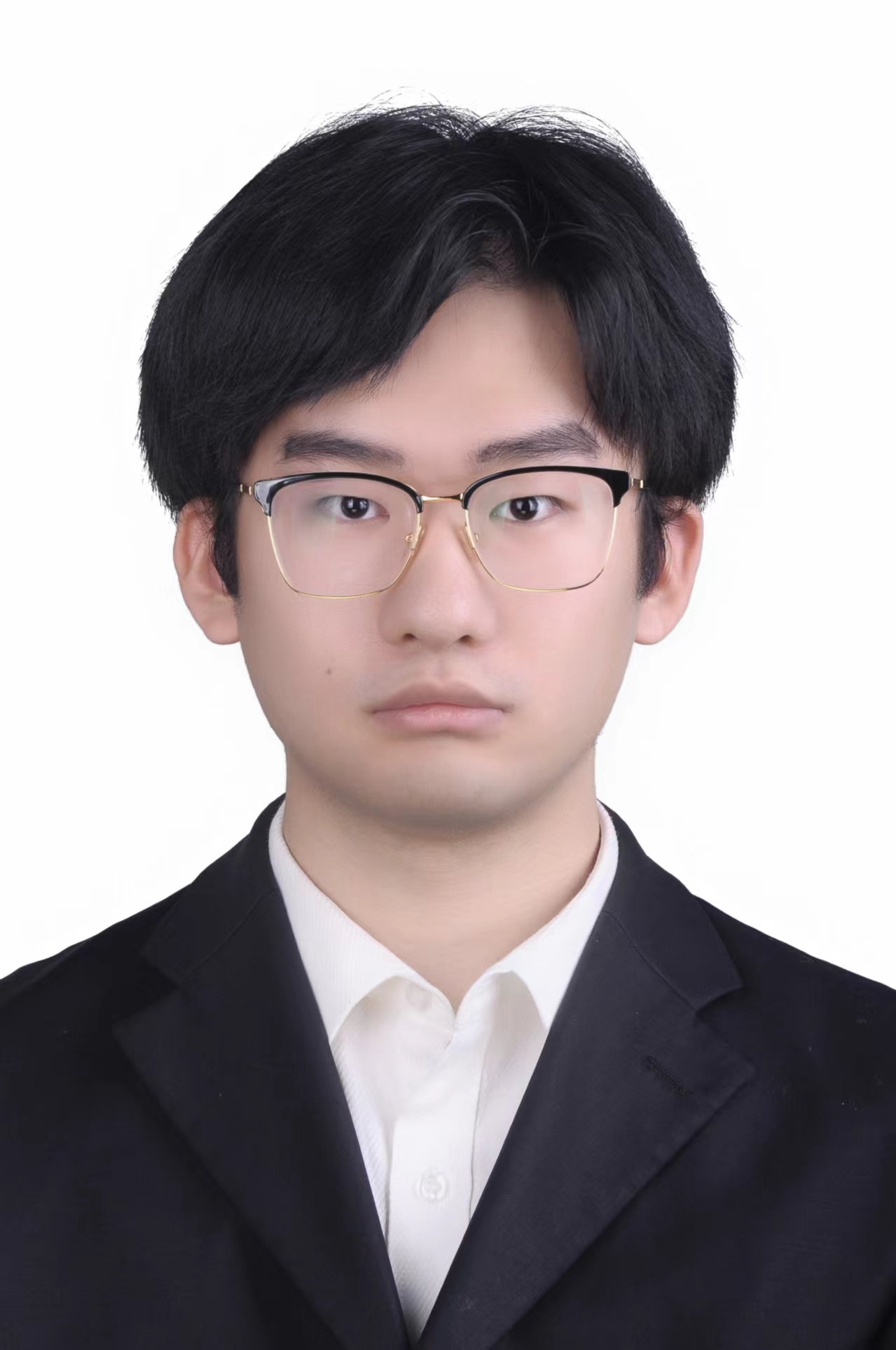}}]{Weisheng Gong}
is a Ph.D. student at the School of Information Science, Northwest University. He graduated from Xi'an Jiaotong University with a Bachelor's degree in 2020. His research interests include autonomous driving and ground robot SLAM, multi-sensor fusion experimental platform construction, dataset collection, and multi-sensor fusion SLAM development.
\end{IEEEbiography}

\begin{IEEEbiography}[{\includegraphics[width=1in,height=1.25in,clip,keepaspectratio]{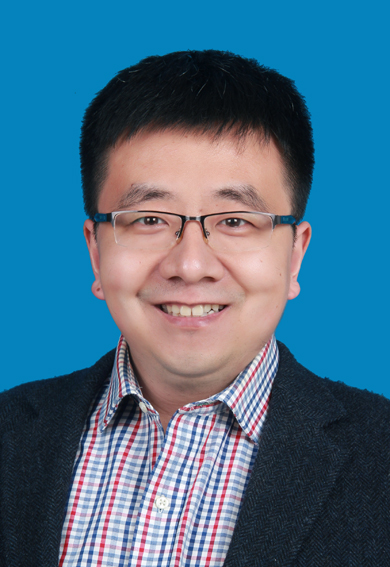}}]{Chen He (Member, IEEE)}
received the B.Eng. degree (summa cum laude) from McMaster University in 2007 and the M.A.Sc. and Ph.D. degrees from The University of British Columbia in 2009 and 2014. He was a Research Engineer at BlackBerry Ltd. and a Post-Doctoral Research Fellow at UBC. He is a Full Professor at Northwest University. His research interests include signal processing, machine learning, multimodal sensing, and embodied intelligence. He is an Associate Editor of the IEEE SIGNAL PROCESSING LETTERS.
\end{IEEEbiography}

\begin{IEEEbiography}[{\includegraphics[width=1in,height=1.25in,clip,keepaspectratio]{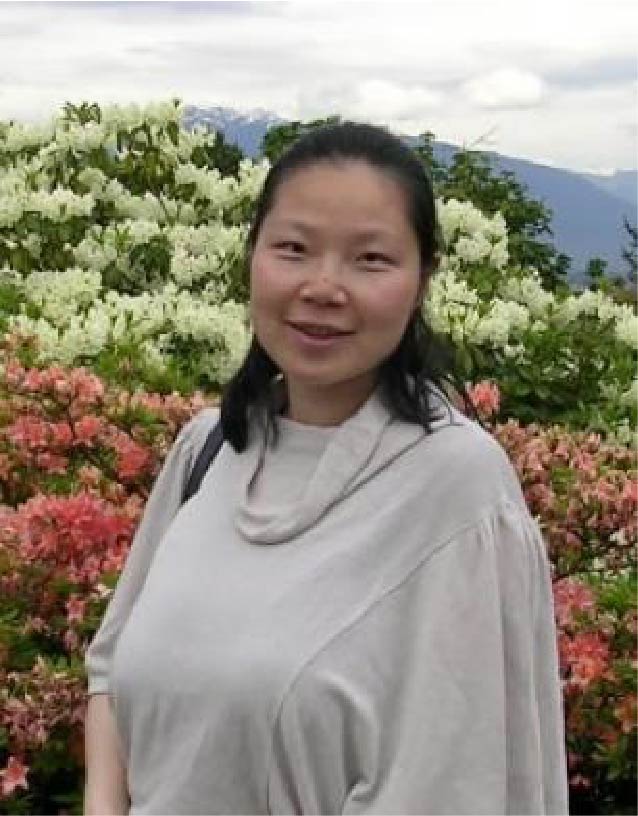}}]{Z. Jane Wang (Fellow, IEEE)}
received the B.Sc. degree in electrical engineering from Tsinghua University in 1996 and the M.Sc. and Ph.D. degrees from the University of Connecticut in 2000 and 2002. Since 2004, she has been with The University of British Columbia, where she is a Professor. Her research interests include statistical signal processing, multimedia security, and biomedical signal processing. She received the University of Connecticut Outstanding Engineering Doctoral Student Award and co-received the IEEE Signal Processing Society Best Paper Award in 2005. She is an Associate Editor of several IEEE journals.
\end{IEEEbiography}
\end{document}